\documentclass[11pt,letterpaper]{article}
\PassOptionsToPackage{hyperfootnotes=false}{hyperref}
\usepackage[margin=1in]{geometry}
\usepackage{amsmath,amssymb,amsthm}
\usepackage[round,authoryear]{natbib}
\usepackage[hidelinks]{hyperref}
\usepackage{mathtools,booktabs,microtype,xurl}
\usepackage{needspace,refcount}
\usepackage{algorithm,algorithmic}

\hypersetup{
  pdftitle={Sample--Memory Tradeoffs for One-Pass Learning with Noisy Labels},
  pdfauthor={Zicheng Lyu and Zengfeng Huang},
  bookmarksnumbered=true
}
\numberwithin{equation}{section}
\newcommand{\paragraphhead}[1]{\par\smallskip\noindent\textbf{#1}\enspace\ignorespaces}
\theoremstyle{plain}
\newtheorem*{conjecture*}{Conjecture}
\newtheorem{theorem}{Theorem}[section]
\newtheorem{proposition}[theorem]{Proposition}
\newtheorem{lemma}[theorem]{Lemma}
\newtheorem{corollary}[theorem]{Corollary}

\theoremstyle{definition}
\newtheorem*{definition*}{Definition}

\theoremstyle{remark}
\newtheorem{remark}[theorem]{Remark}

\newcommand{\E}{\mathbb E}
\newcommand{\F}{\mathbb F}
\newcommand{\X}{\mathcal X}
\newcommand{\A}{\mathcal A}
\newcommand{\calD}{\mathcal D}
\newcommand{\one}{\mathbf 1}
\newcommand{\dd}{\mathrm d}
\newcommand{\bad}{\mathcal B}
\newcommand{\cP}{\mathcal P}
\AtBeginDocument{\lefthyphenmin=2\relax\righthyphenmin=3\relax}

\DeclareMathOperator{\acc}{acc}

\newcommand{\Teff}{T_{\mathrm{eff}}}
\newcommand{\Bhist}{B_{\mathrm{hist}}}

\newcommand{\proofmark}[3][3]{%
  \leavevmode\vadjust{\hbox{\raisebox{1.25\baselineskip}[0pt][0pt]{%
    \pdfbookmark[#1]{#2}{outline.#3}}}}\ignorespaces}

\title{Sample--Memory Tradeoffs for\\
  One-Pass Learning with Noisy Labels}
\author{Zicheng Lyu\\
  \normalsize Fudan University\\
  \normalsize Shanghai, China\\
  \small\texttt{lyuzicheng@gmail.com}
  \and
  Zengfeng Huang\thanks{Corresponding author.}\\
  \normalsize Fudan University\\
  \normalsize Shanghai Innovation Institute\\
  \normalsize Shanghai, China\\
  \small\texttt{huangzf@fudan.edu.cn}}
\date{}
\begin{document}
\maketitle

\begin{abstract}
We study one-pass learning from $T$ independent uniform inputs. Each label is independently replaced by a uniform label with probability $1-\delta$.
For a uniform target among the $2^n$ polynomial functions of degree at most $d$ on $\F_q^m$, the optimal memory is $\Theta(n+(m-\log_q T)_+^{d+1})$ bits, both for recovery with probability at least $2/3$ and for prediction at any fixed expected clean accuracy in $(1/q,1)$.
Here $q,d\ge2$ are fixed, $\delta\ge\delta_0>0$, $T\ge Cn/\delta^2$ for sufficiently large $C$, and $\log T=o(n)$.
For arbitrary $0<\delta\le1$, both costs are $\Theta_\varepsilon(mn/\delta^2)$ when $Cn/\delta^2\le T\le q^{(1-\varepsilon)m}$ for fixed $0<\varepsilon<1$.
The algorithms work for every target.

We also resolve the noisy parity conjecture of Garg, Kothari, Liu, and Raz~\citeyearpar{garg2021memory}.
For a uniform $n$-bit parity and fixed $0<b<1/2$, any learner using at most $2^{bn}$ samples and at most $a_b n^2/\delta^2$ bits has recovery probability at most $2^{-\Omega_b(n)}$ for sufficiently small $a_b>0$ and all $0<\delta\le1$.
The same bound holds for the expected advantage of the best classifier visited, with one classifier fixed in advance for each time and state.
For general learning matrices and input distributions, we give a memory lower bound in terms of posterior agreement.
\end{abstract}

\section{Introduction}
\label{sec:intro}

Learning parity from random linear equations is a classical problem in
memory-bounded learning~\citep{raz2019fast,garg2021memory}.
For a uniform target $X\in\F_2^n$, each sample gives a uniform row
$Z\in\F_2^n$ and $Z\cdot X$ flipped independently with probability
$(1-\delta)/2$. Recovering $X$ with probability at least $2/3$ takes
$\Theta(n/\delta^2)$ samples with unrestricted memory.

Now let $n=1+m+\binom m2$ and form each row
$Z=(1,(a_i)_i,(a_i a_j)_{i<j})$ from a uniform $a\in\F_2^m$.
Then $Z\cdot X$ evaluates a quadratic polynomial at $a$.
The sample complexity stays the same (Appendix~\ref{sec:poly-cap}).
Storing the samples for empirical risk minimization (ERM)~\citep{angluin1988noisy}
costs $O(n^2/\delta^2)$ bits for parity and $O(mn/\delta^2)$ bits for
quadratics, since $a$ specifies the row.

\begin{center}
\itshape
How much memory can extra samples save in one-pass learning,\\
and how does the answer depend on the row distribution?
\end{center}

For example, fix the flip rate below $1/2$ and take
$T=\lfloor 2^{m-\sqrt m}\rfloor$. We show that recovering a parity
still requires $\Theta(n^2)$ bits, whereas $n+O(1)$ bits suffice to
recover a quadratic. The same gap holds for predicting a fresh clean
label at any fixed expected accuracy in $(1/2,1)$.

\paragraphhead{Polynomial learning.}
Let $2^n$ be the number of polynomial functions of degree at most $d$
on $\F_q^m$, for fixed $q,d\ge2$. Draw a uniform target and evaluate
it at independent uniform inputs. Independently replace each
label by a uniform field element with probability $1-\delta$.
Write $s_T=\max\{m-\log_q T,0\}$. For $\delta\ge\delta_0>0$,
the optimal memory for either recovery or prediction is
\[
 \Theta\!\left(n+s_T^{d+1}\right)
 \qquad\text{for } T\ge Cn/\delta^2,\quad \log T=o(n).
\]
Here $C$ is sufficiently large. We require recovery with probability at
least $2/3$ or prediction at any fixed expected clean accuracy in
$(1/q,1)$. Thus linear memory suffices exactly when
$s_T=O(n^{1/(d+1)})$ (Theorem~\ref{thm:poly}).
For arbitrary $0<\delta\le1$, the optimal cost is
$\Theta_\varepsilon(mn/\delta^2)$ throughout
$Cn/\delta^2\le T\le q^{(1-\varepsilon)m}$ for fixed $0<\varepsilon<1$
(Section~\ref{sec:polylower}).

\paragraphhead{Noisy parity.}
For uniform rows, \citet{raz2019fast} proved a quadratic memory lower
bound in the noiseless case for subexponentially many samples.
With noise, \citet{garg2021memory} proved an $\Omega(n^2/\delta)$
lower bound and conjectured that storing the samples is optimal up to
constant factors unless the learner reads exponentially many samples.
We resolve their conjecture. For each fixed $0<b<1/2$ and every
$0<\delta\le1$, the optimal memory for both tasks is
$\Theta_b(n^2/\delta^2)$ whenever
$\lceil16n/\delta^2\rceil\le T\le2^{bn}$ (Theorem~\ref{thm:parity}).
Table~\ref{tab:results} compares the two problems at the same sample budgets.

\begin{table}[!ht]
\centering
\small
\setlength{\tabcolsep}{3pt}
\renewcommand{\arraystretch}{1.16}
\begin{tabular*}{\textwidth}{@{\extracolsep{\fill}}lccccc@{}}
\toprule
\textbf{Target class} & \textbf{Input entropy (bits)} & $T=\lceil Cn\rceil$ & $T=\lfloor 2^{m/2}\rfloor$ & $T=\lfloor 2^{m-m^{3/4}}\rfloor$ & $T=\lfloor 2^{m-\sqrt m}\rfloor$\\
\midrule
Parity on $\F_2^n$ & $n$ & $\Theta(n^2)$ & $\Theta(n^2)$ & $\Theta(n^2)$ & $\Theta(n^2)$\\
Quadratics on $\F_2^m$ & $m$ & $\Theta(n^{3/2})$ & $\Theta(n^{3/2})$ & $\Theta(n^{9/8})$ & $n+o(n)$\\
\bottomrule
\end{tabular*}
\caption{Optimal memory in bits for recovery and for prediction at any fixed expected clean accuracy $a_\star\in(1/2,1)$ (Theorems~\ref{thm:parity} and~\ref{thm:poly}). Inputs and targets are uniform, $n=1+m+\binom m2$, the flip rate is fixed below $1/2$, and $C$ is sufficiently large.}
\label{tab:results}
\end{table}

To see why the row distribution matters, draw two targets independently
from the learner's posterior. We call their agreement on a fresh input,
normalized to zero at chance and one at certainty, \emph{posterior
agreement}. For parity this is exactly the probability that the draws
coincide. For polynomials, knowing a restriction guarantees agreement on
an entire subspace even when many targets remain possible.
Theorem~\ref{thm:main} gives a general memory lower bound in terms
of this quantity. Our prediction lower bounds
allow an evaluator who knows the target to select the best classifier
visited, with one classifier fixed in advance for each time and state.

For polynomials, prediction and recovery have the same memory cost up to
constant factors in the regimes above. When $\delta$ tends to zero, it
remains open whether linear memory for prediction always suffices for
recovery at the same sample budget, even for binary quadratics at
accuracy $11/12$ (Section~\ref{sec:discussion}).

\section{Related Work}
\label{sec:related}

\paragraphhead{Memory-bounded learning.}
Early work related memory constraints in learning to limits on communication~\citep{shamir2014fundamental,steinhardt2016memory}.
Recovery lower bounds cover sparse parity \citep{kol2017time} and for mixing or extractor matrices \citep{moshkovitz2017mixing,moshkovitz2018entropy,garg2018extractor}.
\citet{brown2022strong} study agnostic learning of sparse linear classifiers on quadratic features. \citet{li2025multipass} prove multi-pass lower bounds.

\paragraphhead{Parity.}
For $Cn\le T=2^{o(n)}$ noiseless samples, Gaussian elimination is optimal at $\Theta(n^2)$ bits \citep{raz2019fast}. The lower bound extends to any fixed number of passes \citep{garg2019two,lyu2023tight} and, in one pass, to prediction with advantage $2^{-o(n)}$ \citep{garg2018extractor}.

With noisy labels, \citet{blum2003noise} study running time, while \citet{garg2021memory} obtain a $1/\delta$ factor in the memory lower bound for binary extractors. \citet[Supplement, Cor.~H.1]{dudeja2024tradeoffs} treat worst-case recovery for sufficiently weak signals with polynomially many passes and polynomial $T\delta^2$. \citet{lu2024memory} use an error matrix for larger alphabets. Theorem~\ref{thm:main} gives a $1/\delta^2$ factor for binary extractors and applies more generally to arbitrary input distributions and fixed label alphabets.

\paragraphhead{Polynomial learning.}
Predicting homogeneous binary quadratics with advantage $2^{-o(m)}$ from $2^{o(m)}$ noiseless samples requires $\Omega(m^3)$ bits \citep{beame2018time}. Bias moments and restriction dimensions have been used to construct extractors \citep{alrabiah2025low,golovnev2024hilbert}. We relate agreement to collision probability at each restriction dimension. For fixed $q,d\ge2$ and $\delta$ bounded away from zero, Theorem~\ref{thm:poly} locates the transition to linear memory at $q^{m-\Theta(m^{d/(d+1)})}$ samples.

\paragraphhead{List decoding.}
Classical Reed--Muller list decoding counts polynomials within a given distance of a table \citep{gkz2008,bhattacharyya2016general}. We ask how many guesses suffice to recover the target from a predictor's stopping state and time, given only a guarantee on its mean accuracy. Weighting nearby polynomials by their margins gives the sharp list length at the minimum distance for degrees $k(q-1)$, $k\ge2$, and large $m$ (Appendix~\ref{app:recovery}).

\paragraphhead{Methods.}
Previous lower bounds track posterior overlaps along truncated paths \citep{raz2017time,garg2018extractor,garg2021memory}. We use H\"older's inequality to bound moments of weighted tests. The resulting density bound resembles approximate max-information \citep{dwork2015generalization}.

\section{Model and Main Results}
\label{sec:model}

\subsection{Learning Problem and Memory Complexity}\label{sec:objectives}

\paragraphhead{Statistical model.}
Fix finite input and target sets $\A,\X$, an input law $\mu$ on $\A$ and a learning matrix $F(a,x)=f_x(a)\in[q]$, where $[q]=\{1,\ldots,q\}$ and $q\ge2$. Put $n=\log_2|\X|$ and fix an integer $T\ge1$. Under $P$, draw $X\sim u=\mathrm{Unif}(\X)$ once. Given $X$, draw $T$ i.i.d.\ pairs $(A_t,B_t)$ with $A_t\sim\mu$ and
\[
 P(B_t=b\mid A_t=a,X=x)
 =\delta\,\one_{\{b=f_x(a)\}}+\frac{1-\delta}{q}.
\]
The signal $\delta\in(0,1]$ gives a binary flip rate of $(1-\delta)/2$.

\paragraphhead{Prediction and recovery.}
The clean accuracy of a classifier $H$ on target $x$ is
\[
 \acc(H,x)=\Pr\{H(A)=f_x(A)\},
\]
where the probability is over a fresh $A\sim\mu$ and the classifier's fresh coins. Abstentions count as errors. Advantage is accuracy minus $1/q$. Recovery means identifying $X$ exactly.

\paragraphhead{One-pass learners.}
After $t$ samples an $S$-bit learner retains only its state $V_t\in W_t$, where $|W_t|\le2^S$. The initial state $V_0$ is independent of $X$ and the data. The learner stops at the first terminal state, at time $\zeta$. Every state in $W_T$ is terminal. For $t<\zeta$ the learner updates with fresh coins,
\[
 V_{t+1}\sim\kappa_t(\cdot\mid V_t,A_{t+1},B_{t+1}).
\]
For $t>\zeta$ set $V_t=\bot\notin W_t$ (Section~\ref{app:transition}). The clock, known parameters and computation are free.

We call a time--state pair $(t,w)$ with $w\in W_t$ a \emph{record}, and a terminal record a \emph{leaf}. Before training, fix a classifier $H_{t,w}$ for each record. From the stopping leaf $Z_*=(\zeta,V_\zeta)$ alone, learner $L$ outputs $H_L=H_{Z_*}$ or decodes $\widehat X_L\in\X$. Both rules may use fresh coins.

\begin{definition*}[Memory complexity]
Fix $1/q<a_\star<1$. Set
\[
\begin{aligned}
 M_{\rm pred}(T)&=\min\{S(L):\E_P\acc(H_L,X)\ge a_\star\},\\
 M_{\rm rec}(T)&=\min\{S(L):P(\widehat X_L=X)\ge 2/3\}.
\end{aligned}
\]
Here $S(L)=\lceil\log_2\max_{t\le T}|W_t|\rceil$. Both criteria average over all randomness. Write $M(T)$ for either minimum, with $\min\varnothing=\infty$.
\end{definition*}

The definition uses only the stopping leaf. Our prediction lower bounds allow a stronger choice. In \emph{hindsight}, an evaluator given $X$ and the path may select any visited classifier before drawing $A$ or the classifier's coins.

Unmarked logarithms are natural and $x_+=\max\{x,0\}$.

\subsection{Noisy Parity}
\label{sec:tight}

Identify $[2]$ with $\F_2$. For parity, $A,X$ are uniform on $\F_2^n$ and $f_X(a)=a\cdot X$. We state Conjecture~1 of \citet{garg2021memory} for constant success, writing $\delta$ for twice their label bias.

\begin{conjecture*}[Garg, Kothari, Liu, and Raz]
For each fixed $\rho\in(0,1)$ there are $a,b>0$ such that for all sufficiently large $n$ and all $0<\delta<1$, recovery with probability at least $\rho$ requires $S\ge an^2/\delta^2$ or $T\ge2^{bn}$.
\end{conjecture*}

\needspace{11\baselineskip}
\begin{samepage}
\begin{theorem}[Parity]\label{thm:parity}
For every fixed $0<b<1/2$ there are $a,c>0$ such that for all sufficiently large $n$ and all $0<\delta\le1$, any learner with
\begin{equation}\label{eq:parity}
 T\le2^{bn},\qquad S\le an^2/\delta^2
\end{equation}
satisfies, for any family $\{H_{t,w}\}$ fixed before training,
\[
 \begin{aligned}
 P(\widehat X=X)&\le2^{-cn},\\
 \E_P\max_{t\le\zeta}\acc(H_{t,V_t},X)&\le1/2+2^{-cn}.
 \end{aligned}
\]
Thus for $\lceil16n/\delta^2\rceil\le T\le2^{bn}$, both tasks have $M(T)=\Theta(n^2/\delta^2)$.
\end{theorem}
\end{samepage}

For both problems in Table~\ref{tab:results}, $\Theta(n/\delta^2)$ samples suffice for recovery by ERM and are necessary even for constant advantage at stopping (Appendices~\ref{sec:poly-cap} and~\ref{sec:fitting}). The difference lies in how much memory extra samples can save.

\subsection{The Polynomial Tradeoff}
\label{sec:polyevals}

For a prime power $q$ and integer $d\ge1$, let $\cP_{m,d}$ be the polynomial functions on $\F_q^m$ of total degree at most $d$. Identify $[q]$ with $\F_q$. Inputs and targets are uniform, with $F(a,f)=f(a)$.

On an affine subspace of dimension $s$ (an \emph{$s$-space}), the possible restrictions are exactly $\cP_{s,d}$. Indeed, in coordinates adapted to the subspace, any such polynomial extends by ignoring the other variables. Write $N(s)=\dim_{\F_q}\cP_{s,d}$ and $N=N(m)$. In bits,
\[
 \ell_s=N(s)\log_2 q,\qquad n=\ell_m=\Theta_{q,d}(m^d).
\]
A sample \emph{hits} a fixed $s$-space if its input lies there. The expected number of hits is $Tq^{s-m}$, at least one exactly when $s\ge s_T$, where $s_x=(m-\log_q x)_+$ for $x>0$. Increasing the dimension by $O(\log m)$ suffices to fit the restriction under the assumptions below (Section~\ref{sec:fit-main}).

\begin{samepage}
\begin{theorem}[Polynomial learning]\label{thm:poly}
Fix $q$ and $d\ge2$. Let $m\to\infty$ with $\delta\ge\delta_0>0$, $T\ge Cn/\delta^2$ for sufficiently large $C=C(q,d)$ and $\log T=o(n)$. For both prediction and recovery,
\begin{equation}\label{eq:tradeoff}
 M(T)=\Theta\!\left(n+s_T^{d+1}\right).
\end{equation}
If $s_T^{d+1}\le cn$ for sufficiently small $c>0$, then $n-o(n)\le M(T)\le n+O(1)$.
\end{theorem}
\end{samepage}

Linear memory suffices exactly when $s_T=O(n^{1/(d+1)})$. At $T=\lfloor q^{\alpha m}\rfloor$ for fixed $0<\alpha<1$, the cost is $\Theta_\alpha(m^{d+1})$. Constants may depend on $q,d,a_\star,\delta_0$.

The algorithms work for every target. For uniform targets and $S\le c'(n+s_T^{d+1})$ with small $c'$, recovery probability at stopping and expected advantage in hindsight are both at most $2^{-\Omega(m)}$ (Section~\ref{sec:polylower}).

\subsection{A General Lower Bound via Agreement}
\label{sec:extractor}

Given a learner's state, draw two targets independently from its posterior. Their agreement on a fresh input measures how well the state predicts the clean label. We normalize accuracy to give score zero at chance and one at perfect accuracy,
\[
 S_H(x)=\frac{q\acc(H,x)-1}{q-1}.
\]
For a target law $\nu$, agreement $A_\nu$ is the mean score of one independent draw against another. To allow a loss of at most $\ell$ bits of min-entropy, let $\calD_\ell$ consist of laws $\nu\le2^\ell u$ for $0\le\ell\le n$. Write
\[
 A_\nu=\E_{x,x'\sim\nu} S_{f_{x'}}(x),\qquad \rho_\ell=\sup_{\nu\in\calD_\ell}A_\nu .
\]
We can also express agreement in terms of label biases. For $g_b(a,x)=(\one_{\{F(a,x)=b\}}-1/q)/(1-1/q)$ and uniform $b$ independent of $a\sim\mu$, write
\[
 \Delta_\nu(a)=\max_b|\E_\nu g_b|,\quad
 A_\nu=(q-1)\E_{a,b}(\E_\nu g_b)^2.
\]
Indeed the agreement at $a$ is $(q-1)\E_b(\E_\nu g_b)^2$, between $\Delta_\nu(a)^2$ and $\min\{1,(q-1)\Delta_\nu(a)^2\}$ (Appendix~\ref{app:risk}).

For binary labels, $A_\nu$ is simply the mean squared difference between the two label probabilities. For the general bound we allow small biases on every input. For $0<h\le\min(k,\ell)$ and $\tau=2^{-h}$ assume
\begin{equation}\label{eq:ex}
 \E_a(\Delta_\nu(a)-\tau)_+^2\le2^{-k}
 \quad\text{for every }\nu\in\calD_\ell .
\end{equation}
The agreement bound $\rho_\ell\le2^{-k}$ implies~\eqref{eq:ex} since $\E_a\Delta_\nu(a)^2\le A_\nu$. The extractor condition $\mu\{\Delta_\nu>\tau\}\le2^{-k}$ for all such $\nu$ also suffices since $\Delta_\nu\le1$. Conversely~\eqref{eq:ex} gives $\rho_\ell\le2(q-1)(2^{-k}+\tau^2)$.

For uniform inputs, the binary $(k,\ell/2)$-$L_2$ extractor condition of \citet{garg2018extractor} with error $2^{-r}$ implies~\eqref{eq:ex} at $h=\min(k,\ell,r)$, since $\|\dd\nu/\dd u\|_{L^2(u)}\le2^{\ell/2}$ for $\nu\in\calD_\ell$.

\needspace{11\baselineskip}
\begin{samepage}
\begin{theorem}[Memory lower bound]\label{thm:main}
Fix $q$ and $0<\varepsilon<1$. Under~\eqref{eq:ex} with $h$ sufficiently large, any learner with $0<\delta\le1$ and
\begin{equation}\label{eq:budgets}
 T\le 2^{(1-\varepsilon)h},\qquad S\le c_{q,\varepsilon} k\ell/\delta^2
\end{equation}
for sufficiently small $c_{q,\varepsilon}>0$
satisfies, for any classifier family fixed before training,
\[
 \begin{aligned}
 P(\widehat X=X)&\le 2^{-\varepsilon\ell/2},\\
 \E_P\max_{t\le\zeta}\acc(H_{t,V_t},X)&\le 1/q+2^{1-\varepsilon h/2}.
 \end{aligned}
\]
\end{theorem}
\end{samepage}

Corollary~\ref{cor:match} matches this bound for prediction under additional size and sample assumptions. For longer polynomial streams the variance estimate in Section~\ref{sec:moments} uses $\rho_\ell$ directly.

\paragraphhead{Proof of Theorem~\ref{thm:parity}.}
\proofmark{Proof of Theorem \getrefnumber{thm:parity} (Parity)}{main.parity}Take independent $X,X'\sim\nu$. Distinct parities agree on half the rows, so for $\nu\in\calD_\ell$,
\[
 A_\nu=\Pr(X=X')=\sum_x\nu(x)^2\le 2^{\ell-n}.
\]
Take $k=\ell=h=n/2$ in~\eqref{eq:ex}. Apply Theorem~\ref{thm:main} with $\varepsilon=1-2b$ to get both bounds under~\eqref{eq:parity} with $a=c_{2,\varepsilon}/4$ and $c=\varepsilon/8$ for large $n$.

For $T\ge L=\lceil16n/\delta^2\rceil$, store the first $L$ samples in $O(n^2/\delta^2)$ bits and run ERM. Every wrong parity disagrees on half the inputs. By~\eqref{eq:agreement} and a union bound, failure has probability at most $2^ne^{-L\delta^2/4}=o(1)$. Correct recovery gives perfect prediction.\hfill$\square$

\section{Memory Lower Bounds from Test Moments}
\label{sec:proof}

We ask how many targets a fixed classifier predicts well, then how likely a learner is to reach a record whose classifier predicts the true target well. The second question reduces to bounding moments of the mass assigned to a fixed target set. The variance bound in Section~\ref{sec:moments} suffices for the polynomial tradeoff. The general lower bound also requires control of rare large updates (Sections~\ref{sec:sampling}--\ref{sec:close-main}).

\subsection{Counting Targets at Visited Records}\label{sec:lists}

\paragraphhead{High scores.}\phantomsection\label{sec:score}
For any classifier $H$, even with abstentions, $(\E_\nu S_H)_+^2\le A_\nu$ (Appendix~\ref{app:risk}). Hence
\begin{equation}\label{eq:high}
 \big|\{x:S_H(x)>\sqrt{\rho_\ell}\}\big|<2^{n-\ell}.
\end{equation}
Otherwise the uniform law on this set belongs to $\calD_\ell$ and has agreement above $\rho_\ell$.

\paragraphhead{Counting visits.}
Define a reference law $Q$ by replacing the labels with independent uniform draws from $u_q=\mathrm{Unif}([q])$. Under $Q$ the learner's path is independent of $X$. We will discard paths of total $P$-probability at most $\eta$ so that the remaining measure $P^\circ$ satisfies, at every layer,
\begin{equation}\label{eq:domination}
 P^\circ(V_t=w,X=x)\le RQ(V_t=w)u(x).
\end{equation}

Fix weights $\psi_z(x)\in[0,1]$ totaling at most $L$ per record $z$. Examples include a list indicator and the output law of a randomized guess ($L=1$). For any visited record $Z$, even selected in hindsight,
\begin{equation}\label{eq:guess}
 \begin{aligned}
 \E_P\psi_Z(X)&\le (T+1)2^S L2^{-n},\\
 \E_P\psi_Z(X)&\le \eta+R(1+\E_Q\zeta)L2^{-n}.
 \end{aligned}
\end{equation}
Indeed $\psi_Z(X)\le\sum_{t\le\zeta}\psi_{t,V_t}(X)$. Each record contributes at most $L2^{-n}$ under the uniform prior. Under~\eqref{eq:domination} multiply this by $RQ(V_t=w)$ and charge the discarded mass once. The factor $1+\E_Q\zeta$ counts expected visits under $Q$. For a stopping leaf this factor is one. With $Q$ in place of $P$ the second bound holds with $R=1$, $\eta=0$.

Applying~\eqref{eq:guess} to the indicators in~\eqref{eq:high} gives
\[
 P\!\left(\max_{t\le\zeta} S_{H_{t,V_t}}(X)>\sqrt{\rho_\ell}\right)
 \le\eta+R(T+1)2^{-\ell}.
\]
The right side also bounds recovery. It suffices to make it at most $2^{-\varepsilon\ell/2}$ for Theorem~\ref{thm:main}, since~\eqref{eq:ex} gives $\sqrt{\rho_\ell}\le2^{-\varepsilon h/2}$ for large $h$ and scores are at most one.

\subsection{One Measure for All Layers}\label{sec:finish}\label{sec:statechoices}

For a fresh pair $(a,b)$ given $X=x$ the likelihood ratio against $Q$ is $L(x)=L_{a,b}(x)=1+\beta g_b(a,x)$, where $\beta=(q-1)\delta$. Thus $0\le L\le q$, $\E_b L=1$ and $\operatorname{Var}_b L=(q-1)\delta^2$ for uniform $b$.

We discard a path as soon as its input sequence fails a test $G$ or its density grows too large. Take $G$ closed under deletion and containing the empty sequence. For now all sequences pass. Write $G_t=G(A_{1:t})$ and $Q_t(w)=Q(V_t=w)$. Let $F_t$ denote survival through time $t$, starting with $F_0=\Omega$. For a test function $v$ define
\[
 \Pi_w[v]=\frac{\E_P[\one_{\{F_t,V_t=w\}}v(A_{1:t},X)]}{Q_t(w)}
\]
with zero ratios off the support. Its mass $\Pi_w[1]$ is the probability of surviving and reaching $w$ under $P$, divided by the probability of reaching $w$ under $Q$. It need not equal one. Write $z_t(w,\cdot)u$ for the target marginal and $z_t=z_t(V_t,X)$, so $z_0=1$.

\paragraphhead{One transition.}\phantomsection\label{app:transition}
On the next edge $(w,a,b,w')$, including transitions to $\bot$, keep the prefix if the input is good and the updated density is at most $R$,
\begin{equation}\label{eq:density}
 F_{t+1}=F_t\cap G_{t+1}\cap\{z_t L(X)\le R\}.
\end{equation}
Under $P(\cdot\cap F_t)$, each edge carries its $Q$-probability times $L\,\dd\Pi_w$ on $(A_{1:t},X)$ by the shared transition kernel. Thus on the edge and target alone the density relative to $Q$ is $z_tL$. Averaging over incoming edges gives
\[
 z_{t+1}\le\E_Q[z_tL\one_{\{z_tL\le R\}}\mid V_{t+1},X]\le R .
\]
For any nonnegative test $v$ on the next prefix, dropping both cuts gives
\begin{equation}\label{eq:edge}
 \Pi_{w'}[v]\le\E_Q[\Pi_w[v(\cdot a)L]\mid w'] ,
\end{equation}
where $v(\cdot a)$ appends $a$ to the input sequence.

\paragraphhead{Testing a target set.}
A small set $E$ can have large conditional atoms. We add a common shift $\sigma>0$ before taking moments to control their influence (Section~\ref{sec:moments}). For $Y_w(v)=\sigma+\Pi_w[v]$ the bound we need for each fixed $E\subseteq\X$ and $0\le t\le T$ is
\begin{equation}\label{eq:recurrence}
 \E_{Q_t}Y_w(\one_E)^p\le C_*^p K^t(\sigma+u(E))^p .
\end{equation}

\begin{lemma}[Common measure]\label{lem:criterion}
Let $1\le\ell\le n$, $B=2^\ell$, $B\sigma\ge4$, $p\ge2$ and $C_*,K\ge1$. Set
\begin{equation}\label{eq:root}
 r_p=2^{(S+1+\ell)/p}C_* K^{T/p},\qquad R=2qr_p.
\end{equation}
If~\eqref{eq:recurrence} holds at this cutoff, then $P^\circ=P(\cdot\cap F_T)$ satisfies~\eqref{eq:domination} with mass at least $1-\eta$, where
\[
 \eta=P(G_T^c)+4qT\delta^2\sigma(r_p-1).
\]
\end{lemma}

\begin{proof}
Since $F_T\subseteq F_t$, $z_t\le R$ gives~\eqref{eq:domination} simultaneously at all layers. To bound the discarded mass we first extend~\eqref{eq:recurrence} from a fixed set to a set chosen by the state. Write $r=r_p$ and $A=\{X\in E_{V_t}\}$ for arbitrary sets $E_w$, including $E_\bot$. Put $b_w=\sigma+u(E_w)$. For each $w$ apply~\eqref{eq:recurrence} to the fixed set $E_w$ and retain just its $w$ term. Summing and applying H\"older gives
\[
\begin{aligned}
 \sigma+P(F_t\cap A)&=\sum_w Q_t(w)Y_w(\one_{E_w})\\
 &\le C_*K^{t/p}\sum_w b_wQ_t(w)^{1-1/p}\\
 &\le r(\sigma+Q(A)).
\end{aligned}
\]
Indeed the sum is at most $(\sum_w b_w)^{1/p}(\sigma+Q(A))^{1-1/p}$ and $\sum_w b_w\le(2^S+1)B\sigma$. Taking $A=\{z_t>r\}$ yields
\begin{equation}\label{eq:cuts}
 \E_Q(z_t-r)_+\le\sigma(r-1).
\end{equation}

\proofmark{Summing the mass of deleted paths}{B.retention}Take $H(y)=(2y-R)_+^2/R$, zero up to $qr$ and at least $y$ above $R$. Monotonicity and Jensen give $\E_QH(z_{t+1})\le\E_Q[H(z_tL)\one_{\{z_tL\le R\}}]$. Thus
\[
 \begin{aligned}
 P(F_t,z_tL>R)&=\E_Q[z_tL\one_{\{z_tL>R\}}]\\
 &\le\E_Q[H(z_tL)-H(z_{t+1})].
 \end{aligned}
\]
First failures of $G$ cost at most $P(G_T^c)$ in total. Summing the display telescopes the terms in $H(z_t)$. Since $H(z_0)=0$ and $H(z_T)\ge0$, it remains to bound the expected increments $H(z_tL)-H(z_t)$.

\proofmark{One secant bound for powers and path deletion}{B.convex}For centered $Z\in[-1,\lambda]$, $\lambda>0$, and convex $f'$, integration of a secant bound gives
\[
 \E f(1+Z)-f(1)
 \le\frac{f'(1+\lambda)-f'(1)}{2\lambda}\E Z^2 .
\]
Indeed for $0\le t\le1$, comparing slopes from $1$ gives $Z(f'(1+tZ)-f'(1))\le tZ^2(f'(1+\lambda)-f'(1))/\lambda$. Integrate in $t$ and average over $Z$.

Apply this to $f(y)=H(zy)$, $z=z_t\le R$, $Z=L-1$ and $\lambda=q-1$. Since $H'$ is convex and $H'(qz)=4(z/r-1)_+$,
\[
 \E_b H(zL)-H(z)\le\tfrac12 z\delta^2H'(qz)\le4q\delta^2(z-r)_+ .
\]
Now sum using~\eqref{eq:cuts}.
\end{proof}

\subsection{The Variance Bound}\label{sec:moments}

For $L_\nu=\E_\nu L$, agreement gives the exact variance $\operatorname{Var}_Q L_\nu=(q-1)\delta^2 A_\nu$. We use this even when conditioning on $E$ could create large atoms.

\paragraphhead{One shifted update.}
Fix $v\ge0$ before $(a,b)$ such that the $X$-marginal $M$ of $v\,\dd\Pi_w$ satisfies $M\le (B\sigma/4)u$. Then
\begin{equation}\label{eq:jensen}
 Y_w(vL)=Y_w(v)(1+\beta Z_b),\quad
 Z_b=\frac{\Pi_w[vg_b(a,\cdot)]}{Y_w(v)}.
\end{equation}
Write $M=(M+\sigma u/2)-\sigma u/2$. The two measures normalize to laws $\nu,u\in\calD_\ell$ since $M+\sigma u/2\le(B\sigma/2)u$. Their masses sum to $Y_w(v)$, so $Z_b$ is a convex combination of $\E_\nu g_b$ and $-\E_u g_b$ with weights fixed before the input.

Thus $\E_{a,b}Z_b^2\le\rho_\ell/(q-1)$ by convexity. Also $\E_b Z_b=0$ and $-\delta\le\beta Z_b\le\beta$. The same secant bound with $f(y)=y^p$, $Z=\beta Z_b$ and $\lambda=\beta$, using $(1+\beta)^{p-1}\le e^{p\beta}$, gives
\begin{equation}\label{eq:update}
 \E_{a,b}(1+\beta Z_b)^p\le 1+\tfrac12 p\delta\rho_\ell(e^{p\beta}-1)=K.
\end{equation}

\paragraphhead{Iteration.}
Take $G\equiv1$, $C_*=1$, $\sigma=4R/B$ and $v=\one_E$, so $M\le Ru$. Initially $Y_w(v)=\sigma+u(E)$ on the support. By~\eqref{eq:edge}, $Y_{w'}(v)\le\E_Q[Y_w(vL)\mid w']$. Jensen and~\eqref{eq:update} therefore multiply the moment by at most $K$ per step, proving~\eqref{eq:recurrence}.

\subsection{Uniform Sampling for Large Updates}\label{sec:sampling}

\proofmark{Growth of the empty-list moment}{B.limit}Theorem~\ref{thm:main} needs $p\asymp_{q,\varepsilon}k/\delta^2$. At this order a single rare input can dominate the $p$th moment. For parity with $\delta=1/n$ and $p\asymp n^3$, let the learner store only $V_1=\one_{\{A_1=0,B_1=0\}}$. With $G\equiv1$, $R>2$ and $\sigma=o(1)$ there is no cut, and $L\equiv1+\delta$ on $V_1=1$. Thus
\[
 \frac{\E_Q Y_{V_1}(1)^p}{(1+\sigma)^p}\ge2^{-n-1}(1+\delta/(1+\sigma))^p=e^{\Omega(n^2)} .
\]
Instead of raising each large likelihood update directly to the power $p$, we use H\"older's inequality to include a fixed power $L^D$, $D=\lceil4/\varepsilon\rceil$, in the test at the preceding layer. Iterating can select any subsequence of inputs. The next lemma controls all such choices at once \citep[cf.][]{wootters2013list}.

\begin{lemma}[Uniform sampling]\label{lem:sampling}
Under Theorem~\ref{thm:main}'s assumptions, with probability at least $1-2^{-3\varepsilon k\ell/4}$ the input sequence satisfies
\begin{equation}\label{eq:weak}
 \sup_{\nu\in\calD_\ell}\sum_i\Delta_\nu(a_i)^2\le9D\ell .
\end{equation}
\end{lemma}

Let $G$ denote~\eqref{eq:weak}, preserved by deletion. We sort biases and count exceptional positions. A capped exponential update and a varying threshold give the bound under~\eqref{eq:ex} (Appendix~\ref{app:sampling}, cf.\ \citealp{lee2017covering}).

\subsection{Weighted Tests for Large Updates}\label{sec:tests}

The list $I$ records the updates transferred to a test at layer $t$. Put $c=\varepsilon/16$, $\gamma=4D^3/c$, $C_*=B^c$ and $p=k/(2\gamma\beta^2)$. For any fixed list $I$ of $j\le T-t$ future input--label pairs, allowing repeats, set
\begin{equation}\label{eq:test}
 m_I(x)=\min\left\{C_*,e^{-\gamma\beta^2 j}\prod_{(a,b)\in I}L_{a,b}(x)^D\right\}.
\end{equation}
Thus $m_\varnothing=1$. Prepend $(a,b)$ to form $I^+$ of length $\le T$. Write $G(I^+)$ for~\eqref{eq:weak} on its inputs. We first show that the cap affects few targets,
\begin{equation}\label{eq:tail}
 G(I^+)\ \Longrightarrow\ u\{m_{I^+}=C_*\}\le 1/B.
\end{equation}
Otherwise, conditioning $u$ on the cap gives $\nu\in\calD_\ell$. Using $L\le e^{\beta g_b}$, averaging over $\nu$ and completing the square in~\eqref{eq:weak} would give the contradiction
\[
 \begin{aligned}
 \log C_* &\le\sum_{I^+}(D\beta\Delta_\nu(a)-\gamma\beta^2)\\
 &\le 9D^3\ell/(4\gamma)<c\ell\log2=\log C_* .
 \end{aligned}
\]

\paragraphhead{Testing compatible prefixes.}
Take $\sigma=q^DRC_* /(B\delta^2)$. For fixed $E,I$ and input prefix $\mathbf a$ put
\[
 v_I(\mathbf a,x)=\one_E(x)\one_{\{G(\mathbf a I)\}}m_I(x).
\]
We prove~\eqref{eq:recurrence} with $v_I$ in place of $\one_E$ on the left for all $|I|\le T-t$, taking
\[
 K=e^{2p\beta\tau}+p\,2^{-(1-\varepsilon/2)k}.
\]
Initially $Y_w(v_I)\le C_*(\sigma+u(E))$. The empty list yields~\eqref{eq:recurrence} since $G_t$ holds on $F_t$.

For the step to $t+1$ fix $|I|\le T-t-1$. By~\eqref{eq:edge},
\[
 Y_{w'}(v_I)\le\E_Q[U\mid w'],\qquad
 U=Y_w(v_I(\cdot a)L).
\]
It suffices to bound $\E_QU^p$ by Jensen. Deletion gives $v_I(\cdot a)\le v_I$.

\paragraphhead{Small updates.}
Use~\eqref{eq:jensen} with $v_I$ fixed before $a$, since $RC_*\le B\sigma/4$. For $z=\max_b|Z_b|$, convexity and~\eqref{eq:ex} give $\E_a(z-\tau)_+^2\le2^{-k}$ given $w$. Put $\bad=\{z>\max(2\tau,\delta)\}$. On $\bad^c$ use
$U\le Y_w(v_I)(1+\beta Z_b)$. For $z\le2\tau$ the $p$th power of the factor is at most $e^{2p\beta\tau}$. For $2\tau<z\le\delta$ use the secant bound of Section~\ref{sec:finish} given $a$ with $\lambda=\beta\delta$. Since $z^2\le4(z-\tau)_+^2$ there, the contribution above one, averaged over $a,b$, is at most
\[
 2p(q-1)2^{-k}(e^{p\beta\delta}-1)
 \le \tfrac12 p\,2^{-(1-\varepsilon/2)k}
\]
for large $k$, since $e^{p\beta\delta}\le2^{k/D}$.

\paragraphhead{Large updates.}
Apply H\"older under $v_I(\cdot a)\,\dd\Pi_w$ with extra mass $\sigma$ at likelihood one. By deletion,
\[
 U^D\le Y_w(v_I)^{D-1}Y_w(v_I(\cdot a)L^D).
\]
The compatibility indicators for $v_I(\cdot a)$ and $v_{I^+}$ coincide. Off the new cap $m_IL^D\le e^{\gamma\beta^2}m_{I^+}$. On it,~\eqref{eq:tail} and $z_t\le R$ bound the integral by $q^DRC_*/B=\delta^2\sigma\le(e^{\gamma\beta^2}-1)\sigma$ since incompatibility gives zero. Thus
\begin{equation}\label{eq:product}
 U^D\le e^{\gamma\beta^2}Y_w(v_I)^{D-1}Y_w(v_{I^+}).
\end{equation}
Raise~\eqref{eq:product} to $p/D$ and apply H\"older again with exponents $D/(D-1)$ and $D$. The two moments are $\E_Q[\one_{\bad}Y_w(v_I)^p]$ and $\E_Q Y_w(v_{I^+})^p$. In the first fix $w$ to gain $\Pr_a(\bad\mid w)\le4\cdot2^{-k}/\delta^2$. In the second fix $(a,b)$ to invoke induction for $I^+$, using independence under $Q$. Hence
\[
 \frac{\E_Q[\one_{\bad}U^p]}{C_*^p K^t(\sigma+u(E))^p}
 \le e^{k/(2D)}(4\cdot2^{-k}/\delta^2)^{1-1/D}.
\]
This is at most $\tfrac12 p\,2^{-(1-\varepsilon/2)k}$ since $e^{k/(2D)}\le2^{k/D}$ and $p\delta^2\to\infty$. Adding the small updates proves the induction.

\subsection{Proof of Theorem~\getrefnumber{thm:main}}\label{sec:close-main}

Take $c_{q,\varepsilon}=c/(2\gamma(q-1)^2)$, so $S\le cp\ell$. Since $T\le2^{(1-\varepsilon)h}$,
\[
 (T/p)\log K\le 2T\beta\tau+T2^{-(1-\varepsilon/2)k}=o(1).
\]
Then $(S+1+\ell)/p\le2c\ell$ gives $r_p=O(B^{3c})$ by~\eqref{eq:root}. Since $\delta^2\sigma=q^D RC_*/B$, Lemma~\ref{lem:criterion} gives
\[
 \begin{aligned}
 \eta+R(T+1)/B
 &\le2^{-3\varepsilon k\ell/4}+O_{q,D}(TB^{7c-1})\\
 &\le 2^{-\varepsilon\ell/2}
 \end{aligned}
\]
since $T\le B^{1-\varepsilon}$ and $7c<\varepsilon/2$. Section~\ref{sec:score} gives both claims.\hfill$\square$

\section{Polynomial Learning}
\label{sec:poly}

\subsection{An Upper Bound via Local Fitting}\label{sec:fit-main}

A restriction to an $s$-space takes $\ell_s$ bits to describe and receives a fraction $q^{s-m}$ of the samples. We first show how to recover the whole polynomial by fitting one restriction at a time. We then show why these same two quantities control the memory needed even for prediction.

\paragraphhead{Learn one variable at a time.}
Write the polynomial in reduced form, with each exponent below $q$. Setting a variable to zero deletes exactly the terms containing it. After learning all terms involving any of the first $i$ variables, subtract their values at each new input from its label. If the earlier fits were correct, this leaves a noisy label of the residual $h_i=f(0^i,\cdot)$.

In round $i$, fit restrictions of $h_i$ to sets of $t$ remaining variables, with $d\le t\le m-i$. If $m-i=t$, fit the whole residual and stop. Otherwise choose $O_d((m/t)^{d-1})$ sets covering all terms involving $x_{i+1}$ and assign each term to one such set. For example, a quadratic fit on $x_{i+1}$ and $t-1$ other variables recovers all $t-1$ corresponding cross terms. Each fit uses fresh samples. All fits in the round use the same residual $h_i$.

A hit requires zeros outside the selected set among the remaining variables, so its probability is $q^{i+t-m}$. Fix $d\le s\le m$. Use $t=s$ for $i<2s$ and $t=d$ thereafter. After $2s$ eliminations even these smaller fits receive hits at least $q^s$ times as often as the initial fit, enough to pay for the larger cover.

\paragraphhead{Reuse the unfilled slots.}
With $r$ coefficients still unwritten, give each fit a block with $K=\Theta((N(t)+\log(qr))/\delta^2)$ expected hits for a fixed overall error budget. Count local inputs and residual labels on the first $K$ hits, or all hits if fewer. Run ERM on these counts, then replace them with the assigned coefficients. Each block decreases $r$, so errors of order $1/r^2$ suffice (Algorithm~\ref{alg:fit}).

For $\delta\ge\delta_0$, $s=s_T+O(\log m)$ suffices. At $O(s)$ bits per hit, counts take $O(s(s^d+\log m))=O(n+s_T^{d+1})$ bits. If also $s_T^{d+1}\le cn$ for small $c$, then $s=o(m)$. While $t>d$, the unused coefficient slots on the last $m-2s$ variables leave $n-o(n)$ bits for counts. At $t=d$ the histogram has a constant number of entries, each with $O(1+\log r)$ possible values. The $r$ free slots absorb this cost up to $O(1)$ bits.

\subsection{Agreement and Collision Probability}\label{sec:predictable}

For parity, agreement equals collision probability. For polynomials the two can differ sharply. Let $\nu$ be uniform on all extensions of a fixed restriction to an affine $s$-space. Two independent draws $f,g\sim\nu$ agree there. At any outside input, adding multiples of an affine form vanishing on the space and equal to one at that input makes the label uniform. Hence $A_\nu=q^{s-m}$ while $\Pr(f=g)=2^{\ell_s-n}$. The next lemma shows that this example is optimal up to constants.

\needspace{10\baselineskip}
\begin{lemma}[Agreement and collisions]\label{lem:bias}
Fix $q,d$ with $d\ge1$. For every law $\nu$ on $\cP_{m,d}$, independent $f,g\sim\nu$ and real $j\ge1$,
\[
 \frac{A_\nu^j}{2^n\Pr(f=g)}
 \le C_\rho^{j-1}\max_{s=0,\ldots,m} q^{(s-m)j}2^{-\ell_s},
\]
where $C_\rho\ge1$ depends only on $q,d$ and equals one for $d=1$. In particular,
\begin{equation}\label{eq:scale}
 q^{s-m}\le\rho_{\ell_s}\le C_\rho q^{s-m}.
\end{equation}
\end{lemma}

\paragraphhead{The moment order.}\phantomsection\label{sec:order-main}
Each term in the maximum comes from a uniform extension law. To make a given dimension $s\ge1$ maximize the expression, choose the moment order to equal the number of coefficients gained by adding variable $s$,
\[
 j=J_{s,d}=N(s)-N(s-1),\qquad J_{0,d}=1.
\]
These increments are nondecreasing by inclusion of monomial sets after relabeling. Since the exponent $(h-m)j-N(h)$ changes by $j-J_{h,d}$ from $h-1$ to $h$, it peaks at $s$. This gives~\eqref{eq:scale} since $\Pr(f=g)\le\|\nu\|_\infty\le2^{\ell_s-n}$ on $\calD_{\ell_s}$.

\paragraphhead{\normalfont\itshape Proof of Lemma~\ref{lem:bias}.}
We first bound a moment under the uniform law $u$, then change measure to $\nu$. Write $S_\nu(f)=\E_{g\sim\nu}S_g(f)$ as a sum of centered label functions. Appendix~\ref{sec:slices} bounds its moments by induction on the number of terms. Remove a term carrying at least half the variance if one exists. Otherwise choose slices so two inputs drawn according to their variance weights collide in a slice with probability at most $3/4$.

This bounds the contribution from any one dominant slice. When two slices are large, split the moment order between them in~\eqref{eq:slice-pair}. Given one slice of uniform $f$, any other is that slice plus a uniform polynomial of degree at most $d-1$ \citep[cf.][]{abbe2023reed}.

For $1\le j\le J_{m,d}$, averaging over constant shifts gives (Appendix~\ref{sec:poly-bias})
\[
 \E_u(S_\nu)_+^{2j}
 \le A_\nu^j C_\rho^{j-1}\max_s q^{(s-m)j}2^{-\ell_s}.
\]
By Jensen with $\E_\nu S_\nu=A_\nu$ and Cauchy--Schwarz,
\[
 A_\nu^{2j}\le[\E_\nu(S_\nu)_+^j]^2
 \le 2^n\Pr(f=g)\E_u(S_\nu)_+^{2j}.
\]
Cancel $A_\nu^j$ when positive. For $j>J_{m,d}$ use $A_\nu\le1$ and the fact that $s=m$ still maximizes the bound.\hfill$\square$

\subsection{Matching Lower Bounds}\label{sec:polylower}

There are two costs to account for. The output must retain enough information to predict well, and the learner must acquire that information in one pass.

\paragraphhead{The output cost from one posterior draw.}\label{sec:draw}
For any joint law of target $f$ and record $Z$, draw a conditionally independent copy $g$ of $f$ given $Z$. Its conditional mean score is the posterior agreement. Thus Section~\ref{sec:lists} and Lemma~\ref{lem:bias}, averaged using Jensen at $j=J_{s,d}$, give
\[
 \begin{aligned}
 (\E S_{H_Z}(f))_+^{2j}&\le (\E S_g(f))^j\\
 &\le C_\rho^{j-1}q^{(s-m)j}2^{n-\ell_s}\Pr(f=g).
 \end{aligned}
\]
For uniform $f$, even the best guess at $Z=z$ contributes at most $\max_h\Pr(f=h,Z=z)\le2^{-n}$ to $\Pr(f=g)$. With at most $2^{\ell_s}$ records we get $\Pr(f=g)\le2^{\ell_s-n}$. Thus $\E S_g(f)\le C_\rho q^{s-m}$. Recording the restriction to an $s$-space attains this bound up to constants.

At $s=m$ put $J=J_{m,d}$. The right side reduces to $C_\rho^{J-1}\Pr(f=g)$, also valid for parity with $J=C_\rho=1$. Under $P$ let $Z$ be any visited record. By~\eqref{eq:guess} with $L=1$, fixed advantage requires $S\ge n-O(J+\log T)$, as does recovery. Appendices~\ref{sec:poly-cap} and~\ref{app:conversion} use the collision and score of this draw.

To apply the same argument during training, we need a count for each fixed classifier $H$. Take $Z$ constant and $f$ uniform on $\{f:S_H(f)>\tau\}$ for $\tau>0$, if this set is nonempty. The collision probability is the reciprocal of its size, so
\[
 |\{f:S_H(f)>\tau\}|\le C_\rho^{J-1}\tau^{-2J}.
\]
Fix $q,d\ge2$, $\log T=o(n)$ and any $\delta$. At $\tau=\sqrt{C_\rho}\,2^{-n/(8J)}=2^{-\Omega(m)}$ this gives at most $2^{n/4}$ targets per record. By~\eqref{eq:guess}, the probability of ever beating $\tau$ is at most $2^{-\Omega(n)}$ if $S\le n/2$, or $\eta+2^{-\Omega(n)}$ if $R\le2^{n/8}$. Add $\tau$ for the mean score. Recovery uses $L=1$ directly.

\paragraphhead{The cost of training.}
We can now assume $S>n/2$. We need a moment order large enough to offset the number of states, yet small enough to control growth over $T$ updates. For $0\le s\le m$ use Lemma~\ref{lem:criterion} with $\ell=\ell_s$, $G\equiv1$, $C_*=1$ and $\sigma=4R/2^{\ell_s}$. By~\eqref{eq:root} and~\eqref{eq:update}, for $p\ge2$,
\[
 \log_2 r_p \le \frac{4S}{p}
 +\frac{T\delta\rho_{\ell_s}}{2\log 2}(e^{p\beta}-1),
\]
since $S+1+\ell_s\le4S$. To pay for truncation over $T$ updates, keep both terms small compared with
\[
 b_s=(\ell_s-\log_2(1+T\delta^2))_+ .
\]
As $\rho_{\ell_s}\asymp q^{s-m}$, solving for the moment order in the second term gives the scale
\[
 p_s=\delta^{-1}\log_q\left(1+\frac{b_s q^{m-s}}{T\delta}\right).
\]
At this order the first term is small only if $S$ is small compared with $b_s p_s$. We show that success in either task requires
\[
 S\gtrsim n+\max_{0\le s\le m} b_s p_s .
\]

Indeed, if $n/2<S\le\varepsilon^2 b_s p_s$ for small $\varepsilon>0$, then $b_s>0$. Take $p=\varepsilon p_s>1/(2\varepsilon)\ge2$ since $b_s\le n$. Then $\log_2 r_p\le C\varepsilon b_s$ for $C=C(q,d)$. The first term is at most $4\varepsilon b_s$. For the second use~\eqref{eq:scale} and $(1+x)^a-1\le ax$ with $x=b_sq^{m-s}/(T\delta)$ and $a=\varepsilon(q-1)/\log q\le1$.

Take $C\varepsilon\le1/16$, so $R=2qr_p\le2^{n/8}$ for large $m$. Since $T\delta^2\le2^{\ell_s-b_s}$ and $1-e^{-x}\le x$ for $x\ge0$,
\[
 \begin{aligned}
 \eta&\le 32q^2 2^{-b_s} r_p^2(1-r_p^{-1})\\
 &\lesssim_{q,d}\varepsilon b_s 2^{-7b_s/8}
 \lesssim_{q,d}\varepsilon 2^{-b_s/2}.
 \end{aligned}
\]
Adding $2^{-\Omega(m)}$ bounds both recovery probability and expected hindsight advantage, even for small $b_s>0$. Choosing $\varepsilon=\varepsilon(q,d,a_\star)$ small enough and maximizing over $s$ proves the bound. Appendix~\ref{sec:unified} evaluates this maximum for weak signals.

\paragraphhead{Matching the fit.}
If $T\delta\le q^{m-2s}$ and $\ell_s\ge2m\log_2 q$, then $b_s\ge\ell_s/2-1\gtrsim m$ and $p_s\ge s/\delta$. Thus recovery probability and expected hindsight advantage are $2^{-\Omega(m)}$ for $S\le c's^{d+1}/\delta$ with small $c'$.
When $s_T^{d+1}\ge n$, take $s=\lfloor s_T/2\rfloor$. Both conditions hold since $T=q^{m-s_T}$ and $\ell_s\gtrsim n^{d/(d+1)}\gg m$. For $\delta\ge\delta_0>0$ this matches the fit. For $s_T^{d+1}<n$ use the output bound. This proves Theorem~\ref{thm:poly}.\hfill$\square$

\paragraphhead{Arbitrary signals.}\phantomsection\label{app:short}
\proofmark{Polynomial learning at arbitrary signal strength}{C.short}For fixed $0<\varepsilon<1$, $q,d\ge2$ and every $0<\delta\le1$, both tasks satisfy for large $C=C(q,d)$
\[
 M(T)=\Theta_\varepsilon(mn/\delta^2),\qquad
 Cn/\delta^2\le T\le q^{(1-\varepsilon)m}.
\]
Take $s=\lfloor\varepsilon m/3\rfloor$, $h=k=(m-s)\log_2q-\log_2 C_\rho$. Then $\ell=\ell_s\asymp n\gg h$ and~\eqref{eq:scale} gives~\eqref{eq:ex}. Apply Theorem~\ref{thm:main} with $\varepsilon/3$ since $(1-\varepsilon/3)^2>1-\varepsilon$. Store $\lceil Cn/\delta^2\rceil$ samples for ERM by~\eqref{eq:agreement}. For $d=1$ take $s=\lfloor m/2\rfloor$ and $\varepsilon=1/2$ in Theorem~\ref{thm:main} to obtain the same cost up to $T=q^{m/4}$.

\section{Prediction and Recovery at a Fixed Budget}
\label{sec:discussion}

Fix $q,d\ge2$ as in Section~\ref{sec:polyevals}. Let $m\to\infty$ with $\log T=o(n)$ and effective sample size $\Teff=T\delta^2\ge Cn$ for sufficiently large $C$. The effective sample size alone does not determine the memory cost. For binary quadratics take $\Teff=2^{m-t}$ with $t=\lfloor\gamma m^{2/3}\rfloor$ for small fixed $\gamma>0$. For either task, \hyperlink{outline.E.linear.3}{Appendix~\ref*{app:varying}} gives
\[
\begin{array}{@{}ccc@{}}
 (T,\delta) &(4\cdot 2^{m-t},1/2)&(2^m,2^{-t/2})\\
 \midrule
 M(T)&n+o(n)&2^{\Theta(m^{2/3})}.
\end{array}
\]

We compare prediction and recovery at the same $T$ and $\delta$. First we ask what can be recovered from a given predictor's stopping leaf. Then we allow the learner itself to change.

\paragraphhead{Decoding a given leaf.}
Knowing the restriction to a hyperplane gives optimal prediction accuracy $1/q+(1-1/q)/q$ but recovery probability only $2^{-\Theta(m^{d-1})}$ (Appendix~\ref{app:poly}). How many guesses suffice if all we know about a predictor is its mean accuracy?

For a table $H:\F_q^m\to\F_q$ let $e_f=1-\acc(H,f)$. Weight each polynomial by its margin inside an error radius $r>0$,
\[
 W_r(H)=\sum_f(1-e_f/r)_+.
\]
If $W_r(H)\le L$ for every table and the predictor has mean accuracy at least $a_\star$, the $L$ most likely targets given the leaf include the true target with probability at least $1-(1-a_\star)/r$ on average. Taking $r=3(1-a_\star)$ gives success at least $2/3$. At each fixed $m$, the shortest list guaranteeing this success for every such predictor over all budgets has length exactly $\lceil\max_H W_r(H)\rceil$ (Appendix~\ref{app:conversion}).

For $d=k(q-1)$, $k\ge2$, and sufficiently large $m$, the maximizers of $W_{q^{-k}}$ differ from a polynomial at exactly one input. At accuracy $1-q^{-k}/3$ the sharp list length is $\Theta_{q,d}(q^{(k-1)m})$ (Proposition~\ref{prop:endpoints}). For binary quadratics it is exactly $\lfloor2^{m+1}/3\rfloor$ at $11/12$, and the sharp threshold for one guess is $20/21$.

This distinction matters even with nearly minimal memory. Take $\delta=m^{-1/4}$ and $\log_2\Teff=m-c\sqrt m+o(1)$ for small $c>0$. Masking the fit in Algorithm~\ref{alg:fit} produces a predictor of mean accuracy at least $11/12$ that forces the full list length with $n+O(\log m)$ bits. Keeping the fit instead gives recovery at the same cost.

\paragraphhead{Changing the learner.}
Proposition~\ref{prop:conversion} converts fixed prediction advantage at stopping to recovery with $KT$ samples and $O(n)$ extra bits for a constant $K$. To stay within $T$, Proposition~\ref{prop:suffix} simulates selected samples and uses the saved samples for validation.

This argument applies to any finite learning problem with separation at least $\Delta>0$, meaning that distinct targets disagree on a fresh input with probability at least $\Delta$. Fix $q,L\ge2$. As $\lambda=\Teff(1-\delta)\to\infty$, a single guess can match the success of an $L$-element list to any fixed tolerance. For $\Delta\le1-1/q$, the largest gain of $L$ guesses over one with full data is $\Theta((1+\lambda)^{-1/2})$ over all such problems.

Returning to polynomials, let $\Delta_d$ be their relative minimum distance~\eqref{eq:poly-separation}. If $a_\star>1-\Delta_d/3$, choose $3(1-a_\star)<r<\Delta_d$. For quadratics this requires $a_\star>11/12$ over $\F_2$ or $a_\star>4/5$ over $\F_5$. The radius-$r$ list has constant size by \citet[Theorem~2]{bhattacharyya2016general} (see also \citealp{gkz2008,gopalan2010fourier,bhowmick2018list}). Thus the list succeeds with probability strictly above $2/3$, leaving room for validation error. For large $\lambda$ validation costs $O(\log(2/\delta))=o(n)$ extra bits. This covers $\delta\le1/2$ under our assumptions. For $\delta>1/2$, Theorem~\ref{thm:poly} already matches the two tasks.

Proposition~\ref{prop:reuse} handles lower accuracies by reusing training samples to test longer lists. For binary quadratics, $a_\star>5/6$ and $\delta\gtrsim m^{-1/5}$ suffice to convert linear prediction memory into linear recovery memory at the same $T$.

\paragraphhead{Open problem.}
For $\delta\to0$, does $M_{\rm pred}(T)=O(n)$ imply $M_{\rm rec}(T)=O(n)$ for every fixed $a_\star\in(1/q,1)$? A separation requires a subsequence with $M_{\rm rec}(T)/n\to\infty$, $M_{\rm rec}(KT)=O(n)$ and $\log_q\Teff=m+o(m^{d/(d+1)})$ (Appendix~\ref{app:varying}). For binary quadratics at $11/12$ and $\delta=m^{-1/4}$, any such subsequence must satisfy $w/\sqrt m\to\infty$ and $w=O(m^{7/12})$, where $w=s_{\Teff}$.

\clearpage
\pdfbookmark[1]{References}{outline.refs}
\setlength{\bibsep}{4pt plus 1pt}
\bibliographystyle{plainnat}
\bibliography{references}

\clearpage
\appendix
% Unnumbered headings for individual proof steps in the appendices.
\raggedbottom
\clubpenalty=9000
\widowpenalty=9000
\displaywidowpenalty=9000

% Prefer a break before a heading to leaving its first lines at the foot
% of a page. No fixed page boundaries within or between appendices.
\AddToHook{cmd/section/before}{\par\needspace{10\baselineskip}}
\AddToHook{cmd/subsection/before}{\par\needspace{5\baselineskip}}
% Keep a short calculation with its lead-in. Mark changes of proof step
% using a small gap, also when the preceding paragraph ends in text.
\setlength{\abovedisplayskip}{7pt plus 2pt minus 2pt}
\setlength{\belowdisplayskip}{7pt plus 2pt minus 2pt}
\setlength{\abovedisplayshortskip}{2pt plus 1pt}
\setlength{\belowdisplayshortskip}{5pt plus 2pt minus 1pt}
\newenvironment{proofsteps}{\par}{\par}
\newcommand{\stepofproof}[1]{%
  \par\addvspace{5pt plus 1pt minus 1pt}\noindent{\normalfont\bfseries #1.}\enspace\ignorespaces}
\newcommand{\appheading}[1]{%
  \par\needspace{4.5\baselineskip}\addvspace{8pt}\noindent{\normalfont\normalsize\scshape #1}\par\nobreak}

% Upright statements and labels, with the original amsthm numbering,
% proof spacing and QED placement.
\makeatletter
\let\th@plain\th@definition
\let\th@remark\th@definition
\makeatother
\NewCommandCopy{\appendixproof}{\proof}
\NewCommandCopy{\endappendixproof}{\endproof}
\renewenvironment{proof}[1][\proofname]
  {\par\needspace{4\baselineskip}\appendixproof[\normalfont\bfseries #1]}
  {\endappendixproof}

\section{Statistical Reductions}\label{app:results}

\subsection{Fitting by Empirical Risk Minimization}\label{app:agreement}

\proofmark{The ERM bound, equation (\getrefnumber{eq:agreement})}{A.erm}Fix $X$. Let $\mathrm{score}(x)$ count matches on $L$ independent samples. For a rival $x$ write
\[
 Y_i=\one_{\{B_i=f_x(A_i)\}}-\one_{\{B_i=f_X(A_i)\}},
 \qquad \pi_x=\Pr_A\{f_x(A)\ne f_X(A)\}.
\]
On agreement $Y_i=0$. On disagreement $\E[Y_i\mid A_i]=-\delta$, so the chord bound on $[-1,1]$ gives
\[
 \E[(1+\delta)^{Y_i}\mid A_i]
 \le \tfrac{1-\delta}2(1+\delta)+\tfrac{1+\delta}2(1+\delta)^{-1}=1-\delta^2/2 .
\]
Average over $A_i$ and apply Markov's inequality to the product,
\begin{equation}\label{eq:agreement}
 \Pr\{\mathrm{score}(x)\ge\mathrm{score}(X)\mid X\}
 \le \E\Big[(1+\delta)^{\sum_{i=1}^L Y_i}\mid X\Big]
 \le (1-\pi_x\delta^2/2)^L\le e^{-L\pi_x\delta^2/2}.
\end{equation}

\begin{corollary}[Prediction without column separation]\label{cor:match}
Consider a sequence of learning problems with $n\to\infty$. Fix $q$ and $a_\star\in(1/q,1)$. Assume~\eqref{eq:ex}, $\ell=\Omega(n)$, $\log|\A|=O(k)$ and $\log(n/\delta)=o(h)$.

For prediction $M(T)=\Theta(kn/\delta^2)$ at every sample budget $Cn/\delta^2\le T\le2^{(1-\varepsilon)h}$
for fixed $0<\varepsilon<1$ and sufficiently large $C$. The lower bound also holds for smaller $T$. This includes $\delta=1$. The same holds for recovery if $\mu\{a:F(a,x)\ne F(a,x^\prime)\}\ge\Delta$ for a constant $\Delta>0$ and every $x\ne x^\prime$.
\end{corollary}

\begin{proof}
Since $\log(n/\delta)=o(h)$, the interval is nonempty and Theorem~\ref{thm:main} gives the lower bound. For fixed $0<b\le1$ and large $C$, store $L=\lceil4(n+1)/(b\delta^2)\rceil\le T$ samples in $O(kL)$ bits. By~\eqref{eq:agreement}, the ERM output $\widehat X$ satisfies
\[
 \Pr(\pi_{\widehat X}\ge b\mid X)
 \le \sum_{x:\pi_x\ge b}e^{-L\pi_x\delta^2/2}
 \le 2^ne^{-2(n+1)}=o(1).
\]
Take $b=(1-a_\star)/2$ for accuracy $\ge(1-b)(1-o(1))>a_\star$, or $b=\Delta$ for recovery.
\end{proof}

\stepofproof{\phantomsection\label{app:near}Nearly identical columns}
\proofmark{Prediction with nearly identical columns}{A.near}Let $x=(y,z)\in\F_2^m\times\F_2$ and $a\in\F_2^m$ be uniform. Set $F(a,x)=a\cdot y$ except $F(0,x)=z$. Unless zero occurs, $z$ remains uniform, so recovery succeeds with probability at most $1/2+T2^{-m-1}$. For $\nu\in\calD_\ell$ let $\nu_Y$ be its marginal on $y$. Changing row zero can only decrease its squared bias. By Section~\ref{sec:extractor},
\[
 A_\nu\le\sum_y\nu_Y(y)^2\le\|\nu_Y\|_\infty\le 2^{\ell-m}.
\]
Thus $k=\ell=h=m/2$ gives prediction cost $\Theta(n^2/\delta^2)$ for $n=m+1$ and $Cn/\delta^2\le T=2^{o(n)}$ with large $C$.

\subsection{Sample Size and Output Memory}\label{sec:poly-cap}

\proofmark{Comparing a posterior guess with uniform labels}{A.likelihood}Let $D$ be the event that the posterior draw in Section~\ref{sec:polylower} equals $X$. Fixed accuracy $a_\star$ gives $P(D)\ge2^{-O_{q,d,a_\star}(J)}$ even in hindsight ($J=1$ for parity). For recovery use the given decoder's success event with $P(D)\ge2/3$ and $J=1$.

Use the same selector and guessing rule under $Q$, extending them arbitrarily on $P$-null records. Include unused samples and put $L_i=L_{A_i,B_i}(X)$ as in Section~\ref{sec:statechoices}. The kernels agree under both laws, and the $L_i$ are independent given $X$ under $Q$. Hence
\[
 \frac{\dd P}{\dd Q}=\prod_{i=1}^T L_i,\qquad
 P(D)^2\le Q(D)\E_Q\prod_i L_i^2=Q(D)(1+(q-1)\delta^2)^T.
\]
By~\eqref{eq:guess} with $L=1$, $2^nP(D)\le(T+1)2^S$ and $2^nQ(D)\le1+\E_Q\zeta$. Taking logarithms gives
\begin{equation}\label{eq:poly-count}
 \min\!\left\{S+\log_2(T+1),\,T\log_2(1+(q-1)\delta^2)+\log_2(1+\E_Q\zeta)\right\}
 \ge n-O_{q,d,a_\star}(J).
\end{equation}
For leaves omit only the last logarithm. Since $J=o(n)$, both tasks at stopping require $T\delta^2=\Omega(n)$. If $\log T=o(n)$, even hindsight prediction requires $T\delta^2=\Omega(n)$ and $S\ge n-o(n)$.

\begin{remark}[The sample budget for parity]\label{rem:horizon}
The lower bound of Theorem~\ref{thm:parity} cannot hold uniformly in $\delta$ up to $T=2^{cn}$ for $c\ge1$. Take $T=2^n$ and $\delta^2=16n/T$. Then $T=\lceil16n/\delta^2\rceil$, so the proof at the end of Section~\ref{sec:extractor} gives vanishing ERM error by~\eqref{eq:agreement}. At layer $t$, the histogram $N_t$ of input--label pairs has $2T$ counts summing to $t$, hence $\binom{t+2T-1}{t}\le 2^{3T}$ possible states. Each step increments one count, and $N_T$ determines every score $\sum_a N_T(a,a\cdot x)$. Thus $3T=o(n^2/\delta^2)$ bits suffice.
\end{remark}

\section{Agreement and Large Updates}\label{app:event}

\subsection{Agreement and Variance}\label{app:risk}
\proofmark{Agreement, prediction and variance}{B.agreement}Fix $a$ and set $y_b=\E_\nu g_b(a,X)$. Then $\sum_b y_b=0$. With $b$ uniform and $p_b=\Pr_\nu\{f_X(a)=b\}=(1+(q-1)y_b)/q$,
\[
 \sum_b p_b y_b=(q-1)\E_b y_b^2,\qquad
 \operatorname{Var}_b L_\nu=\beta^2\E_b y_b^2=(q-1)\delta^2\sum_b p_b y_b.
\]
Averaging over $a$ gives $A_\nu$ and $\operatorname{Var}_Q L_\nu$ respectively, since $\E_b L_\nu=1$ at every $a$ (Sections~\ref{sec:extractor} and~\ref{sec:moments}).

At most $q-1$ entries are negative. By Cauchy--Schwarz and rearrangement,
\[
 \sum_b(y_b)_+^2\le\Big(\sum_b(-y_b)_+\Big)^2\le(q-1)\sum_b(-y_b)_+^2
 \quad\Longrightarrow\quad\sum_b(y_b)_+^2\le(q-1)\E_b y_b^2.
\]
Apply this to both signs of $y$. For any table $H$, Jensen gives
\[
 (\E_\nu S_H)^2=(\E_a y_{H(a)})^2\le\E_a\Delta_\nu(a)^2
 \le A_\nu\le(q-1)\E_a\Delta_\nu(a)^2.
\]
Fill abstentions and average over tables for the positive-part bound in Section~\ref{sec:lists}.

\subsection{Uniform Sampling and Large Updates}\label{app:sampling}

\begin{proof}[Proof of Lemma~\ref{lem:sampling}]
Starting from $\pi=u$, we update $\pi$ at selected inputs. We count all possible update sequences before choosing $\nu$, then control the selected biases by the decrease in relative entropy.

For $g=\pm g_b(a_i,\cdot)$ and $\lambda\in\{0,1/T,\ldots,1\}$ set $v=\pi e^{\lambda g}$ and choose $c$ so $\pi'=\min\{2^\ell u,cv\}$ sums to one. For any $\nu\in\calD_\ell$,
\[
 \begin{aligned}
 \E_\nu\log(\pi'/\pi)
 &\ge\lambda\E_\nu g+\E_{\pi'}\log(\pi'/v)\\
 &\ge\lambda\E_\nu g-\log\E_\pi e^{\lambda g}
 \ge\lambda(\E_\nu g-\E_\pi g)-\lambda^2/2 .
 \end{aligned}
\]
Indeed $\log(\pi'/v)$ is maximal off the cap and $\nu\le\pi'$ on the cap. The next two bounds use Jensen and $(\log\E_\pi e^{\lambda g})''\le1$, a variance bound since $|g|\le1$.

\stepofproof{Counting}
Fix $s$ distinct update positions in order, their signs, labels and step sizes. Conditioning on the inputs there fixes $\pi$ and leaves the unused inputs independent. Set
\[
 t_s=\frac1{\sqrt{k(s+1)}},\qquad r_s=(D-1)s+\lceil\ell\rceil .
\]
By~\eqref{eq:ex}, $\Pr_a\{\Delta_\pi(a)>\tau+t_s\}\le2^{-k}/t_s^2$. The probability that some update sequence leaves at least $r_s$ such unused positions is at most
\[
 \sum_{s=0}^{T-1}(4qT^2)^s\binom T{r_s}(k(s+1)2^{-k})^{r_s}
 \le\sum_{s\ge0}(4qT^2)^s(ekT2^{-k})^{r_s}
 \le2^{-3\varepsilon k\ell/4}.
\]
Here $r_s\ge s+1$ and $ekT2^{-k}\le 2^{-7\varepsilon k/8}$ for large $k$. Since $(D-1)\varepsilon>3$, the geometric ratio is at most $4q\,2^{-5k/8}$.

\stepofproof{Selection}
Outside this event fix $\nu\in\calD_\ell$ and sort $d_i=\Delta_\nu(a_i)$ in decreasing order. Among the first $s+r_s\le T$ positions, at most $s$ are used and at most $r_s-1$ unused ones have $\Delta_\pi(a_i)>\tau+t_s$. Pick an unused $i$ with $\Delta_\pi(a_i)\le\tau+t_s$ and choose $g$ with $\E_\nu g=d_i$. Rounding $(d_i-\tau-t_s)_+$ down to the grid gives
\[
 c_s:=\E_\nu\log(\pi'/\pi)\ge\lambda^2/2,\qquad
 d_{s+r_s}\le d_i\le t_s+2/T+\sqrt{2c_s},
\]
since $\tau\le1/T$. The log ratios telescope to give $\sum_s c_s\le\ell\log2$ as $\pi\le2^\ell u$.

The indices $s+r_s=\lceil\ell\rceil+Ds$ start blocks of at most $D$ terms. Bound each block by its first entry and use $\sum_s t_s^2\le(1+\log T)/k\le1$ for large $k$. Thus
\[
 \sum_i d_i^2\le\ell+3\Big(4/T+D\sum_s t_s^2+2D\sum_s c_s\Big)
 \le\ell+3(4/T+D+2D\ell\log2)\le9D\ell .\qedhere
\]
\end{proof}

\section{Agreement and Local Fitting for Polynomials}\label{app:poly}

A restriction to an $s$-space costs $\ell_s$ bits. Its input mass $q^{s-m}$ determines both its contribution to agreement and the rate at which it receives samples.

\stepofproof{Dimension}
Reducing modulo $x_i^q-x_i$ and applying successive root bounds gives the basis $\{x^\alpha:|\alpha|\le d,\ \alpha_i<q\}$. Comparing with squarefree and unrestricted monomials,
\[
 \sum_{j=0}^{\min(s,d)}\binom sj\le N(s)\le\binom{s+d}d
 \quad\Longrightarrow\quad
 (s-d+1)_+\le(d!N(s))^{1/d}\le s+d.
\]
Hence $N(s)=s^d/d!+O_d((1+s)^{d-1})$ and
$\min\{s:\ell_s\ge\ell\}=(d!\ell/\log_2q)^{1/d}+O_d(1)$ for $1\le\ell\le n$.

\proofmark[2]{Dimension increments and hyperplane restrictions}{C.hyperplane}Counting squarefree terms containing $x_i$, or dividing by $x_i$ for an upper bound, gives
\[
 \binom{i-1}{d-1}\le J_{i,d}\le\binom{i+d-1}{d-1}
 \quad\Longrightarrow\quad \ell_i-\ell_{i-1}\asymp_{q,d} i^{d-1}.
\]
Given a uniform target's restriction to a hyperplane, the optimal accuracy is $1/q+(1-1/q)/q$ and recovery probability is $2^{\ell_{m-1}-n}$ ($2^{-m}$ for binary quadratics) by Section~\ref{sec:predictable}.

\stepofproof{Distance}
For $d=a(q-1)+b\ge1$, $0\le b<q-1$, the relative minimum distance for $s\ge\lceil d/(q-1)\rceil$ is \citep[Sec.~1.2.1]{bhattacharyya2016general}
\begin{equation}\label{eq:poly-separation}
 \Delta_d=q^{-a}(1-b/q)\ge 2^{1-d}(1-1/q).
\end{equation}
For a reduced leading term $x^\alpha$ in lexicographic order, successive root bounds give
$\Pr_x\{f(x)\ne0\}\ge\prod_i(1-\alpha_i/q)\ge\Delta_d$.
Filling to degree $d$ and moving degree to larger exponents up to $q-1$ can only decrease the product. Padding with variables makes the bound valid for every $s$. Each degree after the first costs at most a factor of two. For sufficient $s$, equality is attained by $a$ zero-coordinate indicators times $b$ distinct factors $x_{a+1}-c$.

\subsection{Weighted Moments by Slicing}\label{sec:slices}

For uniform $f\in\cP_{m,d}$ and $t\in\F_q$, consider centered functions $\phi_a:\F_q\to\mathbb C$ with
\[
 Z=\sum_a\phi_a(f(a)),\qquad
 \E_t\phi_a(t)=0,\qquad v_a=\E_t|\phi_a(t)|^2,\qquad \sum_a v_a=1.
\]
For equal weights on a single nontrivial additive character, see \citet{beneliezer2012random} over $\F_2$ and \citet{beame2020bias} over odd prime fields.

\begin{lemma}[Moments of centered label functions]\label{lem:weighted-moments}
For every finite field, $m\ge0$, $d\ge1$ and real $j\ge1$, with $c_d=16d-15$,
\[
 \E|Z|^{2j}\le M_{m,d}(j):=q^{c_d(j-1)+\sum_{i=1}^m(j-J_{i,d})_+}.
\]
\end{lemma}

\begin{proof}
By H\"older, $\log\E|Z|^{2j}$ is convex in $j$. The bound $\log M_{m,d}(j)$ is affine between consecutive integers. Thus we may take $j$ integral and induct on the number of nonzero terms for all $m,j,d$.

Affine interpolation gives pairwise uniformity, hence $\E|Z|^2=\sum_a v_a=1$. For $d=1$, Cauchy--Schwarz gives $|Z|^2\le q^m\sum_a qv_a=q^{m+1}$, so
$\E|Z|^{2j}\le q^{(m+1)(j-1)}=M_{m,1}(j)$.

\stepofproof{Balancing the slices}
\proofmark{Choosing a direction by collisions}{C.balance}Let $j,d\ge2$ and $M=M_{m,d}(j)$. If $v_a\ge1/2$, remove this term and apply induction to the normalized remainder, if nonzero. Since $\log_q M\ge c_d(j-1)\ge5j$,
\[
 \|Z\|_{2j}
 \le \sqrt{qv_a}+\sqrt{1-v_a}\,M^{1/(2j)}
 \le \big(q^{-2}+2^{-1/2}\big)M^{1/(2j)}
 \le M^{1/(2j)} .
\]
Otherwise choose a uniform linear form $L$, including zero. Distinct inputs collide with probability $1/q$, so for real weights $w_a$,
\begin{equation}\label{eq:slice-collision}
 \E_L\sum_b\Big(\sum_{L(a)=b}w_a\Big)^2
 =\frac1q\Big(\sum_a w_a\Big)^2+\Big(1-\frac1q\Big)\sum_a w_a^2.
\end{equation}
For $w=v$, the right side is at most $1/q+(1-1/q)/2\le3/4$. Take a form attaining at most this value as the last coordinate (it cannot be zero). Put $f_b(x)=f(x,b)$ and write
\[
 \omega_b=\sum_x v_{(x,b)},\quad
 \sqrt{\omega_b}Z_b=\sum_x\phi_{(x,b)}(f_b(x)),\quad
 Z=\sum_b\sqrt{\omega_b}Z_b .
\]
Take $Z_b=0$ on empty slices. Since $\sum_b\omega_b^2\le3/4$, each slice has fewer terms, so $\E|Z_b|^{2j}\le M_{m-1,d}(j)\le M$.

\stepofproof{Conditioning on one slice}
\proofmark{One pair of fixed slices}{C.slices}For $b\ne c$, cancellation lowers the degree of $f_c-f_b$. The linear map
\[
 f\mapsto(f_b,f_c-f_b)\in\cP_{m-1,d}\times\cP_{m-1,d-1}
 \quad\text{has right inverse}\quad
 (g,h)\mapsto g(x)+\frac{t-b}{c-b}h(x).
\]
Thus conditional on $f_b$, $f_c-f_b$ is uniform. Translating the label functions by $f_b(x)$ preserves centering and variance. For any positive integer split $l+k=j$, induction gives
$\E[|Z_c|^{2k}\mid f_b]\le M_{m-1,d-1}(k)$. Multiply by $|Z_b|^{2l}$ and average for the first inequality. We choose the split for the second.
\begin{equation}\label{eq:slice-pair}
 \E |Z_b|^{2l}|Z_c|^{2k}
 \le M_{m-1,d}(l) M_{m-1,d-1}(k)\le M q^{-j-15k}.
\end{equation}
Put $a_i=J_{i-1,d}$ and $b_i=J_{i,d-1}$. Then $J_{i,d}\le a_i+b_i$ by counting terms containing $x_i$ that omit $x_{i-1}$ and dividing the rest by $x_{i-1}$ ($i=1$ is immediate).

Follow a path of unit steps right or up from $(1,1)$ through the nondecreasing pairs $(a_i,b_i)$, continuing if needed. Its point $(l,k)$ on $l+k=j$ is comparable to each pair coordinatewise, so
\[
 (l-a_i)_++(k-b_i)_+=(j-a_i-b_i)_+\le(j-J_{i,d})_+ .
\]
Summing and using $a_1=1$ and $c_d-c_{d-1}=16$ gives the exponent in~\eqref{eq:slice-pair},
\[
 \log_q\frac{M}{M_{m-1,d}(l)M_{m-1,d-1}(k)}
 \ge l-1+16k+c_{d-1}\ge j+15k .
\]

\stepofproof{One large slice or two}
\proofmark{One large slice or two}{C.sum}Let $E=\{\max_b\sqrt{\omega_b}|Z_b|\ge31|Z|/32\}$. Then
\[
 \E[\one_E|Z|^{2j}]
 \le M(32/31)^{2j}\sum_b\omega_b^j
 \le M\big((32/31)^4\cdot3/4\big)^{j/2}\le7M/8.
\]
On $E^c$, Cauchy--Schwarz applied first to $Z$ and then to
$Z-\sqrt{\omega_b}Z_b$ gives distinct $b,c$ with
$|Z_b|\ge |Z|/\sqrt q$ and $|Z_c|\ge |Z|/(32\sqrt q)$.
Summing over all ordered pairs and using~\eqref{eq:slice-pair},
\[
 \E[\one_{E^c}|Z|^{2j}]
 \le q^j32^{2k}\sum_{b\ne c}\E |Z_b|^{2l}|Z_c|^{2k}
 \le q^2 32^{2k}q^{-15k}M\le M/8 .\qedhere
\]
\end{proof}

\subsection{From Label Moments to Agreement}\label{sec:poly-bias}

\proofmark{Centered labels of a posterior draw}{C.scores}We apply Lemma~\ref{lem:weighted-moments} to the score $S_\nu$ in Lemma~\ref{lem:bias}. For $y_a(t)=\E_{h\sim\nu}g_t(a,h)$, Appendix~\ref{app:risk} gives
\[
 S_\nu(f)=\sum_a q^{-m}y_a(f(a)),\qquad
 \E_t y_a(t)=0,\qquad
 \sum_a \E_t\big(q^{-m}y_a(t)\big)^2=\frac{A_\nu}{(q-1)q^m}.
\]
We may assume $A_\nu>0$, since otherwise $S_\nu=0$.

\proofmark{Constant shifts and the positive moment}{C.bias}To bound just the positive part, fix $f$ and put $z_c=S_\nu(f+c)$. Since $\sum_c z_c=0$, the \hyperlink{outline.B.agreement.3}{zero-sum inequality} and Jensen give
\[
 \sum_c(z_c)_+^{2j}
 \le\Big(\sum_c(z_c)_+^2\Big)^j
 \le (q-1)^j\big(\E_c |z_c|^2\big)^j
 \le (q-1)^j\E_c|z_c|^{2j}.
\]
Average over uniform $f$, which is invariant under constant shifts. For $1\le j\le J_{m,d}$,
\[
 \begin{aligned}
 \E_u(S_\nu)_+^{2j}
 &\le \frac{(q-1)^j}{q}\,\E_u |S_\nu|^{2j}
 \le A_\nu^j q^{-mj-1} M_{m,d}(j)\\
 &= A_\nu^j C_\rho^{j-1}\max_{0\le s\le m} q^{(s-m)j}2^{-\ell_s}.
 \end{aligned}
\]
Here $\sum_i(j-J_{i,d})_+=\max_s(sj+1-N(s))$ by monotonicity of the increments, and $C_\rho=q^{c_d}$ ($C_\rho=1$ suffices for $d=1$, when $j=1$).

Let $\nu_U$ be uniform on extensions of a fixed restriction to an $s$-space $U$. Taking $j=J_{s,d}$ in the proof of Lemma~\ref{lem:bias} gives the comparison
\[
 \rho_{\ell_s}\asymp_{q,d} A_{\nu_U}=q^{s-m}=\Pr\{A\in U\}.
\]
\subsection{Local Fitting on Coordinate Subspaces}\label{sec:fitting}

\proofmark{Covering the monomials in one round}{C.cover}This same probability sets the block length in Algorithm~\ref{alg:fit}. In round $i$ the residual $h_i=f(0^i,\cdot)$ has $m-i$ variables. Fitting on $t$ of them requires zeros in the other $m-i-t$. Thus
\[
 \pi=\Pr\{\text{hit}\}=q^{i+t-m}
 \quad\Longrightarrow\quad
 \text{block length for $K$ expected hits}=K/\pi=Kq^{m-i-t}.
\]
If $m-i=t$, one fit covers the entire residual. Otherwise we need only the terms containing $x_{i+1}$. For $d=1$ one set suffices. For $d\ge2$, group the variables after $x_{i+1}$ into blocks of size $\lfloor(t-1)/(d-1)\rfloor$, allowing a shorter last block.

Each term uses at most $d-1$ blocks. Unite up to $d-1$ blocks, add $x_{i+1}$ and pad to size $t$. Among these $O_d((m/t)^{d-1})$ sets assign each term to its first covering set, even if its coefficient is zero. Skip empty assignments. For $0<\varepsilon\le1$ use
\begin{equation}\label{eq:hits}
 L_t(u)=\left\lceil\frac{2}{\Delta_d\delta^2}\big(N(t)\log q+2\log(qu)\big)\right\rceil,\qquad u\ge1 .
\end{equation}

Within each round the fits use fresh blocks and the same residual (Section~\ref{sec:fit-main}).

\begin{algorithm}[H]
\small
\caption{One-pass fitting on coordinate subspaces}\label{alg:fit}
\proofmark{Algorithm \getrefnumber{alg:fit}. One-pass fitting on coordinate subspaces}{C.algorithm}\textbf{Parameters.} Initial dimension $d\le s\le m$ and error budget $0<\varepsilon\le1$.\\
\textbf{Residual label.} Subtract from $B$ only the terms learned in earlier rounds, evaluated at $A$.\par
\begin{algorithmic}[1]
\FOR{$i=0,\ldots,m-d$}
 \STATE Set $t=s$ if $i<2s$ and $t=d$ otherwise.
 \FOR{each assigned set of $t$ variables in round $i$}
  \STATE With $r$ coefficients unwritten, set $K=L_t(r/\varepsilon)$ and read $Kq^{m-i-t}$ fresh samples.
  \STATE Count up to $K$ hits in order. A hit has zeros outside the set among $x_{i+1},\ldots,x_m$.
  \STATE Fit $p\in\cP_{t,d}$ by ERM on local inputs and residual labels with a fixed tie rule.
  \STATE Store the assigned coefficients of $p$ and clear the counts.
 \ENDFOR
 \STATE \textbf{if} $m-i=t$ \textbf{then return} the polynomial with the stored coefficients.
\ENDFOR
\end{algorithmic}
\end{algorithm}

\begin{proofsteps}
\stepofproof{Correctness}
\proofmark{Residual labels and the first incorrect fit}{C.correct}The last round is $i=m-s$ if $m<3s$, and $i=m-d$ otherwise. Conditional on earlier success, subtracting $f-h_i$ preserves the noise law. Correct fits recover all terms involving $x_{i+1}$, leaving $h_{i+1}$ or completing recovery.

In each block $H\sim\operatorname{Bin}(K/\pi,\pi)$ counts hits. Given their positions the local inputs are i.i.d.\ uniform. With $z=1-\Delta_d\delta^2/2$, equations~\eqref{eq:agreement} and~\eqref{eq:poly-separation} give, for each rival,
\[
 \Pr\{\text{rival ties or wins}\}
 \le \E z^{H\wedge K}
 \le (1-\pi+\pi z)^{K/\pi}+z^K
 \le 2e^{-K\Delta_d\delta^2/2}.
\]
By~\eqref{eq:hits}, the conditional error is at most $2q^{N(t)}e^{-K\Delta_d\delta^2/2}\le 2(\varepsilon/(qr))^2$. Since $r$ strictly decreases, the probability of any error is at most $2(\varepsilon/q)^2\sum_{r\ge1}r^{-2}\le\varepsilon$.

\stepofproof{Sample count}
\proofmark{Sample count for all fitting dimensions}{C.cost}Each fit uses $K\le L=L_s(N/\varepsilon)$ expected hits. Summing over rounds at the two dimensions gives
\[
 \begin{aligned}
 T_{\rm use}
 &\lesssim_d L\left[(m/s)^{d-1}q^{m-s}\sum_{0\le i<2s}q^{-i}
            +(m/d)^{d-1}q^{m-d}\sum_{i\ge2s}q^{-i}\right]\\
 &\lesssim_d L(m/s)^{d-1}q^{m-s}\big[1+(s/d)^{d-1}q^{-s-d}\big]
 \lesssim_d L(m/s)^{d-1}q^{m-s}.
 \end{aligned}
\]
For $s=m$, a single block uses exactly $L$ samples.

\stepofproof{Peak memory}
\proofmark{Peak memory on every path}{C.peak}There are at most $q^{s+1}$ local input--label pairs. Count histograms with one extra bin for unused quota, or encode each count separately. The histogram costs at most
\[
 \Bhist=\log_2\binom{L+q^{s+1}}{L}
 \le\min\left\{L\log_2\!\big(e(1+q^{s+1}/L)\big),\ q^{s+1}\log_2(1+L)\right\}
\]
bits. On the last transition of each block we replace counts by assigned coefficients.

For $t>d$, terms on the last $m-i-1$ variables remain unwritten until the end of the round. Since $i+1\le2s$, their slots leave $\ell_{m-i-1}\ge\ell_{(m-2s)_+}$ bits free. For $t=d$ the count storage grows as $O_{q,d}(\log(1+\log r))$ in $r$. Subtracting the $r$ free slots gives
\[
 q^{d+1}\log_2(1+L_d(r/\varepsilon))-r\log_2q
 \lesssim_{q,d}\log(2/\delta)+\log(1+\log(1/\varepsilon)).
\]
Combining the two cases gives
\[
 S\le n+(\Bhist-\ell_{(m-2s)_+})_+
 +O_{q,d}\big(\log(2/\delta)+\log(1+\log(1/\varepsilon))\big).
\]

\stepofproof{Choosing the dimension}
\proofmark{Fitting within a prescribed budget}{C.dimension}For $\Teff=T\delta^2\ge Cn$ with large $C=C(q,d)$ and $\log(1/\varepsilon)\le n$, take
\[
 s=\min\{m,\lceil s_{\Teff}+2\log_q n\rceil\},
 \qquad
 \delta^2 L\lesssim_{q,d}s^d+\log m+\log(1/\varepsilon)=O(n).
\]
Eventually $s\ge d$ and $L\le T$. If $s<m$, then $q^{m-s}\le\Teff/n^2$, so
$T_{\rm use}\lesssim_{q,d}(n/\delta^2)m^{d-1}\Teff/n^2=O_{q,d}(T/m)$.
For the first histogram bound use
$q^{s+1}/L\le q^2n^2\delta^2 q^{s_{\Teff}}\le q^2 n^2 q^{s_T}$
since $L\ge\delta^{-2}$. This yields
\begin{equation}\label{eq:poly-space}
 \Bhist\lesssim_{q,d}\delta^{-2}\big((s_{\Teff}+\log m)^d+\log(1/\varepsilon)\big)(s_T+\log m).
\end{equation}
Take $\varepsilon=\min\{1/3,1-a_\star\}$ for both tasks. If $\delta\ge\delta_0$ and $s_T^{d+1}\le cn$ for small $c$, then $\Bhist=O((s_T+\log m)^{d+1})$ fits in $\ell_{(m-2s)_+}=n-o(n)$ bits.
\end{proofsteps}

\begin{corollary}[Linear memory with weak signals]\label{cor:linear}
\proofmark{A sufficient budget for linear memory}{C.linear}Fix $q,d\ge2$. Let $m\to\infty$ with $\Teff=T\delta^2\ge Cn$ and $\log T=o(n)$. For small $c$ and large $C'$ depending only on $q,d$, take $s=\lfloor\log_q(cn/(\log(2/\delta)+\log\log(m+2)))\rfloor$. For either task,
\[
 \Teff\ge C'q^{m-s}(m/s)^{d-1}(s^d+\log m)
 \quad\Longrightarrow\quad n-o(n)\le M(T)\le n+O_{q,d,a_\star}(\log(2/\delta)).
\]
For fixed $A>0$ and $\delta\ge m^{-A}$ it suffices that $\Teff\ge C_{q,d,A}q^m(\log m)^2/m$.
\end{corollary}

\begin{proof}
Equation~\eqref{eq:poly-count} gives the lower bound. Since $\delta^{-2}\le T$ and $\log T=o(n)$, we have $s\to\infty$ and $s=O(\log m)$. For fixed $\varepsilon$, the sample count and the second histogram bound give
\[
 \begin{aligned}
 \delta^2 T_{\rm use}
 &\lesssim_{q,d}q^{m-s}(m/s)^{d-1}(s^d+\log m)\le \Teff/C',\\
 \Bhist&\lesssim_{q,d}q^s\big(\log(2/\delta)+\log\log(m+2)\big)\le cn .
 \end{aligned}
\]
Take $C'$ large and $c$ small so $T_{\rm use}\le T$ and $\Bhist\le n/2\le\ell_{m-2s}$.
For $\delta\ge m^{-A}$ use $s\asymp\log m$ and $q^{-s}\lesssim_{q,d,A}(\log m)/n$.
\end{proof}

\section{Prediction and Recovery for Polynomials}\label{app:recovery}
\subsection{Decoding a Leaf and Combining Independent Blocks}\label{app:conversion}

\stepofproof{Decoding by posterior mass}
\proofmark{The posterior rule for guesses and lists}{D.decode}At a leaf with posterior $\nu$, let $H$ be the table of pointwise posterior modes and $\nu_{(i)}$ the masses in decreasing order. The weights in $W_r(H)$ lie in $[0,1]$, so
\[
 W_r(H)\le L
 \quad\Longrightarrow\quad
 \sum_{i\le L}\nu_{(i)}\ge \E_\nu(1-e_f/r)_+\ge 1-\E_\nu e_f/r .
\]
Since $H$ minimizes conditional error, averaging gives the bound $1-(1-a_\star)/r$ from Section~\ref{sec:discussion}.

\proofmark{Mean error among contributors}{D.mean}Call the $J$ targets with $e_f<r$ \emph{contributors}. For $J>0$ their mean error $\bar e$ satisfies $W_r(H)=J(1-\bar e/r)$. Set $D=1-1/q$. To attain this weight we need
\[
 0<b<D,\qquad r=3b,\qquad J\ge2
 \quad\Longrightarrow\quad \bar e\ge b .
\]
If $2b\ge1$, all targets contribute and $\bar e=D$. If all pairwise distances are $\ge2b$, average $e_f+e_g\ge2b$ over distinct contributors.

Otherwise choose a nonzero $u$ of least degree with weight $<2b$ and an input translate $v\ne u$. Then $\deg(u-v)<\deg u$, so $u-v$ has weight $\ge2b$ and $u,v$ are independent.

Suppose $\bar e<b$. Some affine $u,v$-plane has contributor mean below $b$. On each diagonal parallel to $u-v$, any two contributors have mean error $\ge b$. Thus some diagonal has a unique contributor $f$, with $e_f<b$. Through any word of error $<b$ both coordinate lines contribute in full, so both meet this diagonal at $f$. Hence $f$ is the only such word in the plane. But $f+u,f-v$ contribute and $f+u-v$ does not. Agreement of three forces the fourth, so
\[
 e_f+e_{f+u}+e_{f-v}\ge e_{f+u-v}\ge 3b .
\]
The remaining contributors in the plane have error at least $b$, a contradiction.

\stepofproof{Attaining the weight}
\proofmark{A converse by masking a polynomial fit}{D.hidden}Take $r=3(1-a_\star)$ and use contributors at radius $3b=r-3\eta>0$. For $J\ge2$ fit $\widehat f$ with failure $\le\eta$. With probability $t=b/\bar e\le1$ choose an independent uniform contributor $g$ and mask the fit. At a fixed time reveal only the branch and its polynomial,
\[
 \begin{array}{c|cc}
 &\text{polynomial}&\text{prediction}\\ \hline
 \text{masked}& z=\widehat f-g&z+H\\
 \text{unmasked}&\widehat f&\widehat f
 \end{array}
 \qquad
 \E[\text{error}]\le\eta+t\bar e=r/3 .
\]
Given the fit, $z$ determines $g$. Thus $\Pr(f,z\mid\text{masked})\le 2^{-n}/J$. Summing over $2^n$ possible $z$ and at most $L$ guesses per $z$ gives
\[
 \tfrac23\le\Pr(\text{success})\le 1-t+tL/J
 \quad\Longrightarrow\quad L\ge J(1-\bar e/(3b))=W_{3b}(H).
\]
This also holds for $J\le1$. Let $\eta\downarrow0$ by ERM at fixed $m$. Continuity gives exact worst-case length $\lceil\max_H W_r(H)\rceil$ over all budgets. For unrestricted records take $\widehat f=f$.

\begin{proposition}[Prediction and recovery]\label{prop:conversion}
Fix $q,d\ge2$ as in Section~\ref{sec:polyevals}, $1/q<a_\star<1$, $\Delta=\Delta_d$ from~\eqref{eq:poly-separation} and $c_{q,d}=2/\Delta-1/(2D)$. For any $T,\delta$, if $a_\star\ge 1-1/(3c_{q,d})$, one guess from the leaf of any predictor meeting $a_\star$ suffices for recovery, so $M_{\rm rec}(T)\le M_{\rm pred}(T)$.

For any $1/q<a_\star<1$ there are $K\in\mathbb N$, $C>0$ depending only on $q,d,a_\star$ such that for all $T,\delta$,
\[
 M_{\rm rec}(KT)\le M_{\rm pred}(T)+Cn,\qquad
 M_{\rm pred}(KT)\le M_{\rm rec}(T)+Cn .
\]
\end{proposition}

\begin{proof}
\proofmark{Average distance from agreement}{D.distance}Take $r=1/c_{q,d}$. For $J\ge2$, let $f,g$ be independent uniform contributors with law $\nu$. Pairwise averaging gives $\bar e\ge\Delta/2$. By Appendix~\ref{app:risk},
\[
 \begin{aligned}
 (1-\bar e/D)^2&\le A_\nu=1-\E\operatorname{dist}(f,g)/D,\\
 \Delta(1-1/J)&\le\E\operatorname{dist}(f,g)
 \le (2-\bar e/D)\bar e\le c_{q,d}\Delta\bar e .
 \end{aligned}
\]
\proofmark{One guess from a stopping leaf}{D.leaf}Thus $W_r(H)\le1$, also immediate for $J\le1$. One guess has error $\le c_{q,d}(1-a_\star)\le1/3$. For quadratics this suffices at $20/21$ ($q=2$) and $57/65$ ($q=5$).

\stepofproof{One posterior draw per block}
\proofmark{Sampling one polynomial from the leaf posterior}{D.sample}Consider an $S$-bit learner meeting either criterion on uniform $g$. A recovery output predicts with accuracy at least $2/3$. Thus a leaf posterior draw $g'$ has mean score at least $\lambda_0=((\min\{a_\star,2/3\}-1/q)/D)^2$ by Section~\ref{sec:polylower}.

\proofmark{Symmetry for a fixed target and input}{D.symmetry}For fixed $f$, draw independent uniform $h\in\F_q^m$, $c\in\F_q^\times$, $R\in\cP_{m,d}$ in each of $K$ independent blocks of length $T$. Run a fresh learner on
\[
 (A+h,cB+R(A+h)),\qquad g(y)=cf(y-h)+R(y).
\]
Given $h,c$, $g$ is uniform with the original sample law, so $(g,g')$ is independent of $(h,c)$. Store $c^{-1}(g'-R)(\cdot+h)$. At each $x$ the error $c^{-1}(g'-g)(x+h)$ uses a uniform input and a uniform nonzero scaling, giving signal $\ge\lambda_0$.

\stepofproof{Voting and memory}
\proofmark{Decoding the vote from the stored polynomials}{D.average}Let $e$ be the error fraction of the pointwise mode. By~\eqref{eq:agreement} on constants, for large $K$,
\[
 \E e\le(q-1)e^{-K\lambda_0^2/2}\le\tfrac{\Delta}{2}\min\{1/3,1-a_\star\},
 \qquad \Pr(e\ge\Delta/2)\le 2\E e/\Delta\le1/3 .
\]
Nearest decoding returns $f$ when $e<\Delta/2$. At a local stop store the vote and wait. State or flag, transformation and votes use width $(2^S+1)q^m(q-1)2^{(K+1)n}$.
\end{proof}

\subsection{Recovery at the Same Sample Budget}\label{app:suffix}

\stepofproof{The effect of one label}
\proofmark{A covariance bound for real sample positions}{D.simulate}The same covariance bound controls both the cost of reserving samples and the gain from allowing several guesses. Put $p=(1+(q-1)\delta)/q$ and $a=(1-\delta)/(qp)$. For $\delta<1$ replace a fixed set of samples by independent draws from $\mu\times u_q$. On the $N\ge1$ remaining real positions, including unread ones, $C_i=\one_{\{B_i=f_X(A_i)\}}$ are i.i.d.\ Bernoulli$(p)$ given $X$. For any statistic $U\in[0,1]$ of target, data and coins pick a uniform independent real position $I$. With $\bar C=N^{-1}\sum_i C_i$,
\[
 d(U):=\E[U\mid C_I=1]-\E[U\mid C_I=0]
 =\frac{\operatorname{Cov}(U,\bar C)}{p(1-p)}
 \le\frac1{2\sqrt{Np(1-p)}} .
\]

\begin{proposition}[From a list to recovery]\label{prop:suffix}
In the model of Section~\ref{sec:objectives} suppose $\mu\{a:f_x(a)\ne f_{x'}(a)\}\ge\Delta>0$ for $x\ne x'$. For an integer $L\ge1$, an $S$-bit learner lists at most $L$ targets at its stopping leaf, possibly at random. Write $p_{\rm list}$ for the probability of including $X$. For every $\varepsilon>0$, if $T\delta^2(1-\delta)\ge C(q,\Delta,L,\varepsilon)$, a one-pass learner recovers $X$ with probability at least $p_{\rm list}-\varepsilon$ using the same $T$ and $S+O_{q,\Delta,L,\varepsilon}(\log(2/\delta))$ bits.

For comparison let $P_L^*(T)$ denote optimal success with a list of length at most $L$ given all $T$ samples and unlimited memory. For fixed $q,L\ge2$ and $0<\Delta\le1-1/q$, put $\lambda=T\delta^2(1-\delta)$. Over all finite problems with separation at least $\Delta$, allowing the number of targets to vary,
\[
 \sup\big(P_L^*(T)-P_1^*(T)\big)\asymp_{q,L,\Delta}(1+\lambda)^{-1/2}.
\]
For $q=L=2$ this supremum is also at least $\tfrac14 e^{-4\lambda}$.

For polynomials as in Section~\ref{sec:polyevals}, fix $q,d\ge2$ and $1-\Delta_d/3<a_\star<1$. Then
\[
 T\delta^2(1-\delta)\ge C(q,d,a_\star)
 \quad\Longrightarrow\quad
 M_{\rm rec}(T)\le M_{\rm pred}(T)+O_{q,d,a_\star}(\log(2/\delta)).
\]
At these accuracies under the assumptions of Section~\ref{sec:discussion}, $M_{\rm pred}(T)=O(n)$ implies $M_{\rm rec}(T)=O(n)$ for all $0<\delta\le1$.
\end{proposition}

\begin{proof}
\proofmark{Deterministic replacement and validation}{D.validate}Fix the top $L$ posterior guesses per leaf under the original law, with arbitrary ties and null leaves. Their success indicator $U$ satisfies $\E U\ge p_{\rm list}$. Simulating position $I$ changes the probability of a correct label from $p$ to $1/q$, keeping wrong labels uniform. Thus the mean loss is $(p-1/q)d(U)$. Before training, fix a position losing at most this average. Repeat under the new law, keeping the list rule fixed.

For $0<\varepsilon<1$ take $h=\lceil2\log(2L/\varepsilon)/(\Delta\delta^2)\rceil$. For large $\lambda$, $h\le T/2$. The learner stops virtually after at most $T-h$ real samples. Validate by ERM on the next $h$, fresh given $X$ and the past. By the covariance bound and~\eqref{eq:agreement},
\[
 \begin{aligned}
 \text{loss from simulation}
 &\le\frac{h(p-1/q)}{2\sqrt{(T-h+1)p(1-p)}}
 \le\frac{\sqrt q\,h\delta^2}{\sqrt\lambda}\le\varepsilon/2,\\
 \text{loss from validation}
 &\le(L-1)e^{-h\Delta\delta^2/2}\le\varepsilon/2 .
 \end{aligned}
\]
\proofmark{State count for simulation and validation}{D.space}Run simulations initially or in the preceding real transition. After $t$ real samples, $i$ simulations and $j$ validations, the virtual layer $t+i-j$ and state determine the list during validation. Recomputing it leaves only the state, $i,j$ and $L$ counts to store, of width $\le2^S(h+1)^{L+2}$.

\stepofproof{The second-largest likelihood}
\proofmark{Bounding the second likelihood by one more observation}{D.gap}For $M=|\X|\ge2$, rank $W_x=\prod_{i=1}^T L_{A_i,B_i}(x)$ in decreasing order with fixed ties. Target $x$ contributes $(W_x/M)\,\dd Q$ on streams, even at $\delta=1$. Hence
\[
 \Gamma:=P_2^*-P_1^*=\E_Q W_{(2)}/M,\qquad
 P_L^*-P_1^*\le(L-1)\Gamma .
\]
For $\delta<1$ append a sample, updating $W$ to $W'$. Set $U=(1-a\max_{y\ne X}W'_y/W'_X)_+$. Given $X$, the prefix and the last input, a correct label minimizes all ratios. When $X$ leads on the prefix, put $r=W_{(2)}/W_{(1)}$. A correct label gives $U\ge1-ar$. A wrong label matching the runner-up gives $U\le1-r$, and occurs given an error with probability at least $\Delta/(q-1)$ over the new input and label. By symmetry of $U$ in all $T+1$ positions,
\[
 \frac{\Delta(1-a)}{q-1}\underbrace{\E_P[\one_{\{X\text{ leads}\}}r]}_{=\E_Q W_{(2)}/M=\Gamma}
 \le d(U)\le\frac1{2\sqrt{(T+1)p(1-p)}} .
\]
Since $1-a=\delta/p$, $(1-a)^2Tp(1-p)=(q-1)\lambda/(1+(q-1)\delta)$. For $\lambda\le1$ use the trivial bound one.

\stepofproof{A matching family}
\proofmark{Independent coordinates and the two noise limits}{D.noise}Take the $M$ coordinates of uniform $[q]^M$ as targets, of separation $1-1/q$. Given the labels under $Q$, the events of making at most $i$ errors are independent across targets. Each such hit has probability $b_i$ and satisfies
\[
 b_i=\Pr\{\operatorname{Bin}(T,1-1/q)\le i\},\qquad
 W_x\ge(qp)^{T-i}(1-\delta)^i=:c_i/b_i\qquad(0^0=1).
\]
To choose $M$, stop independently with probability $b_i/(1+b_i)$ before each coordinate. Let $N$ count the draws. Ignoring misses, hits and stops are equally likely. Since $\E N=1/b_i$,
\[
 \Pr(\text{at least two hits})=1/4=b_i\E N/4 .
\]
Averaging over $N$ gives some $M\ge2$ with
\[
 \Pr(\text{at least two hits}\mid N=M)\ge Mb_i/4
 \quad\Longrightarrow\quad
 \Gamma\ge \frac1M\frac{Mb_i}4\frac{c_i}{b_i}=c_i/4 .
\]

For $Y\sim\operatorname{Bin}(T,1-p)$, differencing $b_i$ gives $\Pr(Y=i)=c_i-ac_{i-1}$ with $c_{-1}=0$. Take $[l,u]$ to be the integers in $[0,T]$ within $2\sigma$ of $\E Y$, where $\sigma^2=Tp(1-p)$. Chebyshev (or $Y=0$ at $\delta=1$) gives
\[
 \tfrac34\le c_u-ac_{l-1}+(1-a)\sum_{i=l}^{u-1}c_i
 \le (1+4(1-a)\sigma)\max_i c_i .
\]
Choose a maximizing $i$ and use $(1-a)^2\sigma^2\asymp_q\lambda$.

For $q=L=2$, $i=0$ gives a lower bound of $p^T/4$. For $\delta<1$ and $M=2$, Jensen and the two factors $1\pm\delta$ give
\[
 2\Gamma=\E_Q\min(W_1,W_2)\ge\frac1{\E_Q(W_1^{-1}+W_2^{-1})}=(1-\delta^2)^T/2 .
\]
With $x=\min\{\delta^2,(1-\delta)/2\}\le\min\{1/4,2\lambda/T\}$, the supremum is therefore at least $(1-x)^T/4\ge e^{-4\lambda}/4$ since $\log(1-x)\ge-2x$.

\proofmark{The list bound below the minimum distance}{D.list}Section~\ref{sec:discussion} gives the polynomial case. Only the final claim uses its asymptotic hypotheses.
\end{proof}

\subsection{Sharp Thresholds for Decoding a Given Leaf}\label{app:endpoints}

\begin{proposition}[Sharp list length at the minimum distance]\label{prop:endpoints}
Fix $q$, $d=k(q-1)$ with integer $k\ge2$, $\Delta=q^{-k}$ and $U=q^m$. For all sufficiently large $m$, consider decoding the stopping leaf of a predictor with mean accuracy $\ge1-\Delta/3$. The smallest list length guaranteeing average success at least $2/3$ uniformly over all such predictors and budgets is
\[
 \lceil W_*\rceil,\qquad W_*=1+\frac{G_k(m)-1}{U\Delta},\qquad
 G_k(m)=\prod_{i=0}^{k-1}\frac{q^m-q^i}{q^k-q^i}.
\]
The maximum $W_*$ of $W_\Delta$ occurs exactly one error away from $\cP_{m,d}$. The length is $\Theta_{q,d}(U^{k-1})$, exactly $\lfloor2^{m+1}/3\rfloor$ for binary quadratics at $11/12$. Over $\F_2$ the one-guess threshold $1-1/(3c_{2,d})$ is sharp. At any lower fixed accuracy some predictors admit no guess with success $2/3$.

Both lower bounds use $n+O_{q,d}(\log m)$ bits with $\delta=m^{-1/4}$, $T=\lceil\sqrt m\,q^{m-cm^\alpha}\rceil$, $\alpha=(d-1/2)/(d+1)$ and small $c=c(q,d)>0$. Keeping the fit recovers with probability $1-o(1)$ at the same cost.
\end{proposition}

\begin{proof}
\proofmark{Fitting accurately enough to preserve rounding}{D.fit}Both lower bounds use the same fit. Take $\varepsilon=\eta=U^{-d-2}$ in Algorithm~\ref{alg:fit}. As $\log(1/\eta)=O_{q,d}(m)\le n$ eventually, the \hyperlink{outline.C.dimension.3}{dimension choice} gives $s=cm^\alpha+O_{q,d}(\log m)=o(m)$ and $T_{\rm use}<T$. By~\eqref{eq:poly-space}, $s_T\le s_{\Teff}\le cm^\alpha$ and $\tfrac12+(d+1)\alpha=d\ge\tfrac32+\alpha$ give
\[
 \Bhist\lesssim_{q,d}\sqrt m\big((cm^\alpha)^{d+1}+m\cdot cm^\alpha\big)
 \lesssim_{q,d}(c^{d+1}+c)m^d .
\]
For small $c$ this fits in $\ell_{m-2s}=n-o(n)$ bits, giving \hyperlink{outline.C.peak.3}{peak memory} $n+O_{q,d}(\log m)$. Apply \hyperlink{outline.D.hidden.3}{masking} at the final transition.

\stepofproof{Two tables}
\proofmark{Counting all subspaces through the origin}{D.masks}For $H=\one_{\{0\}}$ use zero and the indicators of linear codimension-$k$ subspaces $A$ (cf.\ \citealp[proof of Thm.~12]{gkz2008}). Each $\one_A=\prod_{i=1}^k(1-u_i^{q-1})$ uses independent linear forms. Counting ordered bases per span gives $G_k(m)$ indicators.
\proofmark{List length at the minimum distance}{D.endpoint}Since $e_0=1/U$ and $e_{\one_A}=\Delta-1/U$,
\[
 W_\Delta(H)\ge 1-\frac1{U\Delta}+\frac{G_k(m)}{U\Delta}=W_*,
 \qquad L\ge W_{\Delta-3\eta}(H)\ge W_*-O_{q,d}(U^k\eta).
\]
The loss $O_{q,d}(U^{-2})$ preserves $\lceil W_*\rceil$ since $U\Delta W_*$ is integral. For $q=d=2$, $W_*=2U/3-1-8/(3U)$ and the fractional part of $2U/3$ is at least $1/3$.

\proofmark{Sharpness of the binary single-leaf threshold}{D.single}On the first $k+1$ coordinates $(y,z)\in\F_q^k\times\F_q$ put
\[
 H=z\one_{\{y=0\}},\qquad f_{a,b}=H-(z-b)\one_{\{y=a\}},
 \qquad e_{f_{a,b}}=(q-1)/q^{k+1}.
\]
Leading terms cancel, so $\deg f_{a,b}\le d$. At $m=k+1$, $q>2$ this gives $W_\Delta\ge U/q>W_*$, explaining the dimension condition. Over $\F_2$ we have $2/\Delta$ targets of error $\Delta/2$. Below the one-guess threshold choose $1/c_{2,d}<r\le\min\{\Delta,3(1-a_\star)\}$. Masking then gives $L\ge2/\Delta-1/(r-3\eta)>1$ eventually.

\stepofproof{Small supports}
\proofmark{Polynomials of small weight}{D.support}We now bound $W_\Delta(H)$ from above. For $\deg f\le j$, $j\ge1$, and $0<\operatorname{wt}(f)<(1+1/q)\Delta_j<1$, take a maximal affine space of codimension $h$ in the zero set. Its one-dimensional enlargements are disjoint outside it. By distance,
\[
 (1+1/q)\Delta_j>\operatorname{wt}(f)
 \ge \frac{q^h-1}{q-1}\,q^{1-h}\Delta_j
 \quad\Longrightarrow\quad h=1 .
\]
At $j=d$ only multiples of affine codimension-$k$ indicators occur (cf.\ \citealp{leducq2013second} and \citealp[Thm.~9]{gkz2008} for $q=2$). Indeed, factoring out all $i$ parallel zero slices gives $\operatorname{wt}(f)\ge(q-i)\Delta_{d-i}/q=(q-i)(i+1)\Delta/q$. Thus $i=q-1$. Recurse on the last slice at degree $d-(q-1)$ down to constants.

\stepofproof{Counting through an error point}
\proofmark{Counting subspaces through an error point}{D.count}Suppose $f$ has error set $E$ with $t=|E|<U\Delta/q$. By the triangle inequality and the small-support bound, each other contributor is $f+c\one_A$ for an affine codimension-$k$ space $A$ and $c\ne0$. Write $l=|E\cap A|$ and $l_c=|\{x\in A:H(x)-f(x)=c\}|$. Then
\[
 \begin{aligned}
 Ue_{f+c\one_A}&=t-l_c+U\Delta-l,\qquad
 \sum_{c\ne0}(l_c+l-t)_+\le(2l-t)_+,\\
 W_\Delta(H)&\le 1+\frac{\sum_A(2|E\cap A|-t)_+-t}{U\Delta}.
 \end{aligned}
\]
For $t=0,1$ this gives $1,W_*$, with equality by translation, subtraction and scaling.

For $t\ge2$, draw $A$ uniformly through $x\in E$. Each other point lies in $A$ with probability $p=(U\Delta-1)/(U-1)\le q^{-2}$. Conditioning on one such point lowers this to $(U\Delta-q)/(U-q)$ off its line through $x$. Thus distinct lines have nonpositive covariance, and each contains at most $q-1$ points besides $x$. Hence
\[
 \begin{aligned}
 \E(l-tp)^2
 &= (1-p)^2+\operatorname{Var}(l)
 \le(1-p)^2+(q-1)(t-1)p(1-p)\\
 &\le 1-2p+(q-1)(t-1)p\le (1-2p)(t+1)/2 .
 \end{aligned}
\]
Here $(q-1)(t-1)\ge1$ and $2qp\le1$. If $z=2l-t>0$, then $2l\ge t+1$ and $4(l-tp)^2=((1-2p)t+z)^2\ge4(1-2p)tz$. Thus
\[
 \E_{A\ni x}\frac{z_+}{l}
 \le\frac{2\,\E(l-tp)^2}{(t+1)(1-2p)t}\le\frac1t .
\]
Each $A$ with $l>0$ occurs $l$ times as we sum over $x\in E$. Consequently
\[
 \sum_A(2|E\cap A|-t)_+
 =G_k(m)\sum_{x\in E}\E_{A\ni x}\frac{z_+}l
 \le G_k(m)
 \quad\Longrightarrow\quad W_\Delta(H)<W_* .
\]

\stepofproof{Tables far from every polynomial}
\proofmark{Counting by unique restrictions}{D.upper}For any $a>0$ we show
\[
 \min_f e_f\ge a
 \quad\Longrightarrow\quad W_\Delta(H)=O_{a,q,d}(\sqrt U)
 \quad\text{and, for }q>2,\quad J=O_{a,q,d}(1).
\]
Taking $a=\Delta/q$ finishes the proof since $W_*\asymp U^{k-1}$. Induct on $k$ from constants. For $q=2$, $k=1$, pairwise independence for uniform affine $f$ gives $\E_f(1-2e_f)^2=1/U$. Pairing complements and applying Cauchy--Schwarz gives $W_{1/2}\le\sqrt U$.

Choose an integer $h\ge2$ and $\epsilon>0$ with $h\epsilon+(1-1/q)^h<a$ and $2q^2\epsilon<\Delta$. Call a hyperplane good if some restriction makes fewer than $\epsilon U$ errors there. Since $2\epsilon U<\Delta U/q^2$, distance gives uniqueness and consistency on intersections. With $h$ independent normals write the planes as $x_i=0$. The shared coefficients agree, so the restrictions extend with error $\le h\epsilon+(1-1/q)^h<a$, impossible. Thus the normals span dimension $<h$, giving $O_{a,q,d}(1)$ good planes.

First count contributors extending a good restriction. Given $i$ compatible parallel restrictions, subtract a common extension. Factoring out the slice equations leaves degree $\le d-i$ on each other slice. For $1\le i<q-1$ some next slice has error $\le q\Delta/(q-i)<(i+1)\Delta=\Delta_{d-i}$, giving $O_{q,d}(1)$ choices by \citet[Theorem~2]{bhattacharyya2016general}.

At $i=q-1$ let $B$ sum the known slice error rates. For last-slice error $e$ the weight is $(1-(B+e)/(q\Delta))_+$. If $B\ge a$, use the same list bound at $q\Delta-a$ (at most $q$ choices for constants). Otherwise every residual fit of degree $\le d-(q-1)$ has $e\ge qa-B\ge a$ since each extends. Apply induction at $q\Delta$.

\stepofproof{Unique restrictions}
\proofmark{Preserving errors on hyperplanes}{D.restrict}Each remaining contributor has error mass $\ge\epsilon$ on every hyperplane. Slice in a uniform direction, keeping one slice, and repeat down to dimension $m_0$. Use the same cuts for all contributors and track each error even above $\Delta$.

\proofmark{Variance on a uniform hyperplane}{D.var}In dimension $t>m_0$ let $\mu$ be uniform, $E$ the error set, $e=\mu(E)$ and $e_P$ the error rate on hyperplane $P$. Take $w_x=q^{1-t}(\one_E(x)-e)$ in~\eqref{eq:slice-collision}. The zero form contributes zero and each $P$ occurs $q-1$ times. Thus for $\kappa=q^{-t/8}$,
\[
 \sum_P(e_P-e)^2=qe(1-e)
 \quad\Longrightarrow\quad
 |\{P:|e_P-e|>\kappa\}|=O_q(\kappa^{-2}) .
\]
Drop this contributor if the chosen normal lies in the span of at most two exceptional normals, costing probability $O_q(\kappa^{-4}q^{-t})=O_q(q^{-t/2})$.

Each internal hyperplane $B$ in a slice lies in $q+1$ ambient hyperplanes. Their normals span a plane containing the chosen normal, so at most one is exceptional. Counting points gives
\[
 e+q\mu(B\cap E)=\sum_{P\supset B}\mu(P\cap E)
 \ge e-\kappa+\min_P\mu(P\cap E).
\]
Thus the minimum hyperplane error mass drops by at most $\kappa$ per step.

Choose $m_0\ge d$ so total deletion probability is below $1/2$ per contributor and $\gamma=\sum_{t>m_0}q^{-t/8}<\epsilon/3$. On survival every slice has error rate $\le\Delta+\gamma$ and error mass $\ge\epsilon-\gamma$ on each internal hyperplane.

If two survivors first coincide on the chosen slice, their difference on some other slice has degree $\le d-1$ and weight $w$ with $2\Delta\le w\le 2(\Delta+\gamma)<(1+1/q)2\Delta$. Hence it vanishes on a hyperplane. Counting their common errors there gives
\[
 2(\Delta+\gamma)\ge e_1+e_2\ge w+2(\epsilon-\gamma)>2(\Delta+\gamma),
\]
where $e_1,e_2$ are their error rates on that other slice. Thus final restrictions are distinct. Taking expectations bounds the count by $2|\cP_{m_0,d}|$.
\end{proof}

\section{Learning with Weak Signals}\label{app:extensions}

Fix $q,d\ge2$ and let $m\to\infty$ with $\log T=o(n)$. We use $\Teff=T\delta^2$ and the training bound $S\gtrsim n+\max_s b_sp_s$ from Section~\ref{sec:polylower}.

\subsection{Optimizing the Training Bound}\label{sec:unified}

\begin{theorem}[One dimension suffices]\label{thm:scales}
Suppose $\Teff=\Omega(n)$. Let $a$ be the least dimension with $\ell_a\ge\log_2(1+\Teff)$. For $\Lambda=\log_q(1+a^{d-1}q^{m-a}/(T\delta))$ and $s_*=a+\lceil\Lambda/2\rceil$,
\begin{equation}\label{eq:unified}
 \delta b_{s_*}p_{s_*}\asymp_{q,d}\delta\max_{0\le s\le m} b_s p_s\asymp_{q,d}\Lambda(1+\Lambda)(a+\Lambda)^{d-1}.
\end{equation}
\end{theorem}

\begin{proof}
By Appendix~\ref{app:poly}, $a=(d!\log_q(1+\Teff))^{1/d}+O_d(1)\to\infty$ and $a=o(m)$. Thus $T\delta\ge\Teff\ge a^{d-1}$ eventually, so $\Lambda\le m-a+1$ and $s_*\le m$. Below $a$, $b_s=0$. Summing $\ell_i-\ell_{i-1}\asymp i^{d-1}$ gives
\[
 0\le b_a<\ell_a-\ell_{a-1},\qquad
 b_{a+t}=b_a+\ell_{a+t}-\ell_a\asymp t(a+t)^{d-1}\quad(1\le t\le m-a).
\]

\proofmark{Evaluating the training bound at the chosen dimension}{E.stronger}For $0\le t\le m-a$, write
\[
 \delta p_{a+t}=\phi(c_t),\qquad
 \phi(u)=\log_q(1+u(q^\Lambda-1)),\qquad
 c_t=\frac{b_{a+t}}{a^{d-1}}q^{-t}.
\]
We have $tq^{-t}\lesssim c_t\lesssim (1+t)^dq^{-t}$. Hence $c_t=O(1)$, and
$c_{t_*}\gtrsim q^{-\Lambda/2}$ for $t_*=\lceil\Lambda/2\rceil$.
By concavity and monotonicity of $\phi$, with $\phi(0)=0$,
\[
 \phi(c_t)\lesssim\phi(1)=\Lambda,\qquad
 \phi(c_{t_*})\gtrsim\phi(q^{-\Lambda/2})
 =\log_q(1+q^{\Lambda/2}-q^{-\Lambda/2})\ge\Lambda/2 .
\]
Thus $\delta p_{s_*}\asymp\Lambda$ even as $\Lambda\to0$. For $t\le2\Lambda$,
$b_{a+t}\lesssim b_{s_*}\asymp(1+\Lambda)(a+\Lambda)^{d-1}$. For $t>2\Lambda$,
\[
 \begin{aligned}
 \phi(c_t)&\le c_t(q^\Lambda-1)/\log q\le c_t\Lambda q^\Lambda\lesssim\Lambda(1+t)^d q^{-t/2},\\
 \delta b_{a+t}p_{a+t}&\lesssim\Lambda a^{d-1}(1+t)^{2d}q^{-t/2}\lesssim\Lambda a^{d-1}.
 \end{aligned}
\]
Together these bounds prove~\eqref{eq:unified}.
\end{proof}

\subsection{Consequences for Varying Signals}\label{app:varying}

\stepofproof{Equal effective sample sizes}
\proofmark{Equal effective sample sizes}{E.linear}For the first budget in Section~\ref{sec:discussion}, $s_T=t-2$ gives $M(T)=n+o(n)$ by Theorem~\ref{thm:poly}. For the second take $s=\lfloor t/4\rfloor$. Then $T\delta=2^{m-t/2}\le2^{m-2s}$ and $\ell_s\gg m$, so Section~\ref{sec:polylower} and~\eqref{eq:poly-space} give
\[
 t^3 2^{t/2}\lesssim M(T)\lesssim n+(t+\log m)^2(\log m)2^t .
\]

\begin{corollary}[A necessary condition for linear memory]\label{app:window}
\proofmark{The range in which prediction and recovery could separate}{E.window}Put $w=s_{\Teff}$ and $h=(d!m)^{1/d}$. If $M(T)=O(n)$ for either task, then
\[
 w\le h+O\left(\log m+\min\left\{(n\delta)^{1/(d+1)},\sqrt{n\delta/h^{d-1}}\right\}\right).
\]
\end{corollary}

\begin{proof}
Assume $w>0$. Then $\Teff=q^{m-w}=\Omega(n)$ by~\eqref{eq:poly-count}, so $a\le h+O_d(1)$.
Section~\ref{sec:polylower} and~\eqref{eq:unified} yield
\[
 \Lambda(1+\Lambda)(a+\Lambda)^{d-1}\lesssim n\delta,\qquad
 q^{w-a}=\frac{q^\Lambda-1}{\delta a^{d-1}}
 \lesssim\frac{\Lambda q^\Lambda}{\delta a^{d-1}}\lesssim nq^\Lambda .
\]
Hence $w\le a+\Lambda+O(\log m)$. If $a+\Lambda<h$ we are done. Otherwise
$\Lambda^2\max\{h,\Lambda\}^{d-1}\lesssim n\delta$, giving both bounds.
\end{proof}

\stepofproof{Implication for the open problem}
Along any separating subsequence in Section~\ref{sec:discussion}, the recovery budget $q^m m^{O(1)}$ in Corollary~\ref{cor:linear} must exceed $\Teff$ since its memory overhead is $o(n)$. Corollary~\ref{app:window} bounds $\Teff$ from below since $\delta\to0$ and $1/d<d/(d+1)$. Thus
\[
 m-o(m^{d/(d+1)})\le\log_q\Teff\le m+O(\log m).
\]
For $\delta\ge m^{-A}$ the upper bound improves to $m-\log_q m+2\log_q\log m+O_{q,d,A}(1)$.
For binary quadratics at $\delta=m^{-1/4}$, $w=O(m^{7/12})$. At accuracy $11/12$, Proposition~\ref{prop:reuse} below and $s_T\le w$ force $m^{3/2}(1+w)/n\to\infty$, hence $w/\sqrt m\to\infty$.

\subsection{Reusing Training Samples for Validation}\label{app:reuse}

\begin{proposition}[Validation on the same stream]\label{prop:reuse}
Under the assumptions of Section~\ref{sec:discussion}, let $1\le j<d$ be an integer and $a_\star>1-\Delta_{d-j}/3$. Then
\[
 M_{\rm rec}(T)\le M_{\rm pred}(T)+
 O_{q,d,a_\star}\big(m^j(1+s_T)/\delta^2+\log T\big).
\]
Thus $M_{\rm pred}(T)=O(n)$ implies $M_{\rm rec}(T)=O(n)$ if $\delta\gtrsim m^{-(d^2-(d+1)j)/(2d+1)}$.
\end{proposition}

\begin{proof}
\proofmark{Counting larger lists by slicing}{E.lists}Fix $3(1-a_\star)<r<r'<\Delta_{d-j}$. At the stopping leaf, list all polynomials within distance $r$ of the table $H$ of pointwise posterior modes. By Markov,
$\Pr(X\text{ is listed})\ge1-(1-a_\star)/r>2/3$.

Let $L_{m,d}(r)$ be the maximum list size over tables. We show $\log L_{m,d}(r)=O(m^j)$ by induction on $j$ (cf.\ \citealp{kaufman2012weight,bhowmick2018list}). The base $j=0$ follows from \citet[Theorem~2]{bhattacharyya2016general}. For each listed $f$, the \hyperlink{outline.D.var.3}{hyperplane variance} in Appendix~\ref{app:endpoints} bounds the number of directions with any slice error above $r'$ by $O(q/(r'-r)^2)$. For large $m$, averaging gives a direction in which at least half the list has all slice errors $\le r'$.

For each such $f$ choose a slice $b$ of error $\le r$. Given $b,f_b$, each $f_c-f_b$ for $c\ne b$ has degree $\le d-1$ by Appendix~\ref{sec:slices} and error $\le r'$ against $H_c-f_b$. Hence
\[
 L_{m,d}(r)\le 2q L_{m-1,d}(r)L_{m-1,d-1}(r')^{q-1},
 \qquad
 \log\frac{L_{m,d}(r)}{L_{m-1,d}(r)}\lesssim m^{j-1}.
\]
Summing over dimensions gives the claim.

\stepofproof{First occurrences}
\proofmark{Simultaneous separation on the training stream}{E.sample}Put $\Delta=\Delta_d$. Divide time into blocks of size $\lfloor\Delta q^m/2\rfloor$ (last possibly shorter). Independently mark each of the $V=O(q^m+T)$ block--input pairs with probability $h/T$, where $h=\lceil C'm^j/\delta^2\rceil=o(T)$. Store only the first label of each marked pair.

For a fixed rival let $Y_i$ be the match difference in Appendix~\ref{app:agreement}, set to zero on repeat visits within a block. Given $X$ and the past, the block's previous inputs have mass at most $\Delta/2$. A fresh input thus separates the targets on a first visit with probability at least $\Delta/2$. The same chord bound gives
\[
 Z_i=(1+\delta)^{Y_i}-1\in[-\delta,\delta],\qquad
 \E[Z_i\mid X,\text{past}]\le-\Delta\delta^2/4 .
\]
By Azuma--Hoeffding and $\Teff\ge Cn$, the probability that $\sum_i Z_i>-\Delta T\delta^2/8$ for any rival is at most $2^n e^{-\Omega_\Delta(T\delta^2)}=e^{-\Omega(n)}$.

\stepofproof{Testing the selected list}
\proofmark{Validation conditional on the full data}{E.resample}Condition on $X$, the full stream and the predictor's coins before imposing storage limits. The list is now fixed. The marks remain independent since the predictor ignores them. Each nonzero $Y_i$ uses a distinct mark. On simultaneous separation, the exponential test of~\eqref{eq:agreement} gives, for each listed rival,
\[
 \Pr(\text{tie or beat }X\mid X,\text{stream, predictor coins})
 \le\prod_i(1+(h/T)Z_i)
 \le e^{(h/T)\sum_i Z_i}\le e^{-h\Delta\delta^2/8}.
\]
Thus ERM on the list adds at most $L_{m,d}(r)e^{-h\Delta\delta^2/8}=o(1)$ error for large $C'$.

\stepofproof{Memory}
Charge failure if more than $2hV/T$ pairs are marked or more than $2h$ marked pairs appear. Chernoff bounds the cost by $e^{-\Omega(h)}$ since $V\ge T$ and at most $T$ pairs appear. Averaging fixes a mark pattern within the first limit with success at least $2/3$. Build it into the transitions. As in Appendix~\ref{sec:fitting}, the marked indices and labels cost at most
\[
 \log_2\binom{2h+\lfloor 2qhV/T\rfloor}{2h}
 =O(h\log(2+q^m/T))=O(h(1+s_T))
\]
bits. At an early stop retain the state and leaf time through $T$ while collecting marked labels. Only the time costs an extra $O(\log T)$ bits.

For linear prediction memory, Corollary~\ref{app:window} gives $s_T\le w\lesssim m^{1/d}+(m^d\delta)^{1/(d+1)}$. At the stated signal scale,
\[
 m^{1/d}\le m^{(d+j)/(2d+1)}\lesssim(m^d\delta)^{1/(d+1)}\lesssim n\delta^2/m^j .\qedhere
\]
\end{proof}

\end{document}